\documentclass{article}
\usepackage{microtype,graphicx,booktabs}
\usepackage[table]{xcolor}
\usepackage[hyperfootnotes=false]{hyperref}

\usepackage[preprint]{icml2027}
\makeatletter
\renewcommand{\ICML@preprint}{\textit{Preprint.}}
\makeatother

\usepackage{amsmath,amssymb,mathtools}
\usepackage{array,balance}
\graphicspath{{figures/}}
\definecolor{paperred}{HTML}{253B58}
\definecolor{tierbg}{HTML}{EDF3FA}
\definecolor{gainblue}{HTML}{2F5878}
\definecolor{band}{HTML}{EBEFF3}
\newcommand{\up}{\,$\uparrow$}
\newcommand{\dn}{\,$\downarrow$}
\newcommand{\NA}{\textemdash}
\newcommand{\tier}[1]{\textcolor{paperred}{\textbf{PaceKV-#1}}}
\makeatletter
\newcommand{\ours}{\noalign{\begingroup\color{tierbg}%
  \hrule height\dimexpr\ht\@arstrutbox+\dp\@arstrutbox\relax
  \kern-\dimexpr\ht\@arstrutbox+\dp\@arstrutbox\relax\endgroup}}
\makeatother
\newcommand{\psgain}[1]{\makebox[24pt][l]{\if\relax\detokenize{#1}\relax\else
  \hspace{2pt}\textcolor{gainblue}{\scriptsize$\blacktriangle$#1}\fi}}
\newcommand{\lpdrop}[1]{\makebox[32pt][l]{\if\relax\detokenize{#1}\relax\else
  \hspace{2pt}\textcolor{gainblue}{\scriptsize$\blacktriangledown$#1\%}\fi}}
\newcommand{\bandhead}[2]{\rowcolor{band}\multicolumn{#1}{l}{\textbf{#2}}\\}
\newcommand{\key}[1]{\textbf{#1.}\enspace}
\newcommand{\app}[1]{Appendix~\ref{app:#1}}
\newcommand{\fig}[1]{\mbox{Figure~\ref{fig:#1}}}
\newcommand{\tbl}[1]{Table~\ref{tab:#1}}
\newcommand{\tabsetup}{\small\setlength{\tabcolsep}{3.6pt}\centering}
\newcommand{\starttab}[1]{\begin{tabular*}{\linewidth}{@{\extracolsep{\fill}\hspace{2pt}}#1@{\hspace{2pt}}}\toprule}
\newcommand{\stoptab}{\bottomrule\end{tabular*}}
\newcommand{\picturefile}[2][1]{\includegraphics[width=#1\linewidth]{Fig#2.pdf}}


\newcommand{\pairedbody}[1]{%
\tabsetup\setlength{\tabcolsep}{4pt}%
\starttab{lrrr}
PaceKV tier / baseline & Lower LPIPS & Mean $\Delta$LPIPS & 95\% confidence interval\\
\midrule
\input{tables/#1.tex} 
\stoptab}

\hypersetup{pdfsubject={Progressive compression of shared activations for full-history video generation}}
\icmltitlerunning{PaceKV: Progressive Coding of Shared Activations for Autoregressive Video Diffusion}

\begin{document}
\twocolumn[
\icmltitle{PaceKV: Progressive Coding of Shared Activations\texorpdfstring{\\}{ }for Autoregressive Video Diffusion}
\begin{icmlauthorlist}
\icmlauthor{Jun Ouyang}{eit}
\icmlauthor{Shankai Chen}{penn}
\icmlauthor{Feng Ding}{sfu}
\icmlauthor{Haisheng Fu}{ubc}
\icmlauthor{Siyu Zhu}{xjtu}
\icmlauthor{Jie Liang}{eit}
\end{icmlauthorlist}
\icmlaffiliation{eit}{Eastern Institute of Technology, Ningbo, Zhejiang, China}
\icmlaffiliation{penn}{University of Pennsylvania, Philadelphia, PA, USA}
\icmlaffiliation{sfu}{Simon Fraser University, BC, Canada}
\icmlaffiliation{ubc}{The University of British Columbia, BC, Canada}
\icmlaffiliation{xjtu}{Xi'an Jiaotong University, Xi'an, Shaanxi, China}
\icmlcorrespondingauthor{Jie Liang}{jliang@eitech.edu.cn}

\icmlkeywords{autoregressive video diffusion, KV cache compression, temporal coding, quantization}
\vskip 0.3in
]
\printAffiliationsAndNotice{}

\begin{abstract}
In autoregressive video diffusion, a fixed key--value (KV) cache budget leaves less space per block as history grows. Higher precision in early reads can improve the fidelity of later frames even after the extra bits are discarded. On Self Forcing, delaying four-bit quantization at fixed peak cache size reduces LPIPS to the BF16 reference by \textbf{43.8\%} over the 84 frames in which both schedules read four-bit history. \textbf{PaceKV} retains the shared input to the key and value projections at full precision while space permits, then encodes each version of a block once and progressively truncates its bitstream. The leading bits account for most of the cross-frame prediction gain, which varies by channel. For each channel, PaceKV selects how many leading bits to encode jointly across frames. Subsequent bits refine each frame independently. Given a byte budget, PaceKV requires no training, target-model calibration, or advance knowledge of video length. Across three backbones, PaceKV-D reduces LPIPS by \textbf{56.4--62.8\%} relative to XQuant-2 at matched peak cache sizes. PaceKV-C uses \textbf{67.4--83.1\%} less peak cache memory than VAR-Q-6 while improving PSNR by \textbf{4.07--5.18~dB}.

\end{abstract}
\begin{figure*}[!t]
\centering
\picturefile[.985]{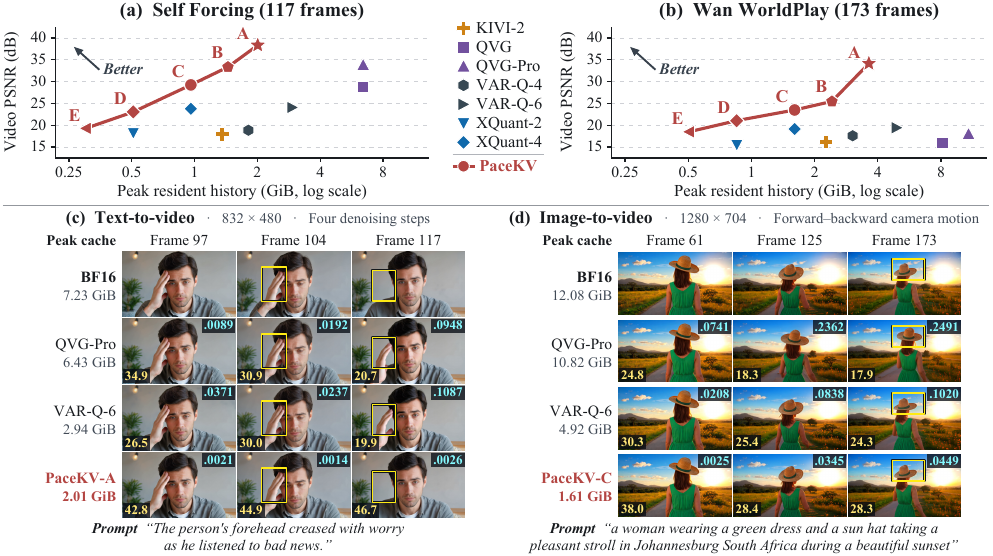}
\caption{\textbf{Full-history video generation.} (a,b) Peak cache memory and video PSNR on 128 inputs per backbone. Upper left is better. Lines connect PaceKV tiers. (c,d) Corresponding frames generated with matched noise on Self Forcing and Wan WorldPlay. Boxes mark corresponding regions. Yellow and cyan show full-frame PSNR (dB) and LPIPS relative to BF16.}
\label{fig:front}
\end{figure*}

\section{Introduction}\label{sec:intro}
Autoregressive video diffusion models respond to new controls as they generate each block \citep{selfforcing,worldplay}. Revisiting a scene may require details from much earlier blocks. At $832\times480$, Self Forcing caches 823~MiB of bfloat16 (BF16) keys and values per block, reaching 47.40~GiB by the final read of a 717-frame video.

Quantization, clustering, and prediction reduce storage per position \citep{qvg,coral,varq}. Following XQuant \citep{xquant}, we cache the shared projection input $X$ and reconstruct keys and values on demand. On Self Forcing, a 0.51~GiB cache holds the first block of $X$ in BF16. By frame 117, nine blocks share that space at roughly two bits per scalar. Quantizing to two bits from the outset introduces error while much of the cache is empty.

\begin{figure*}[!t]
\centering
\picturefile[.96]{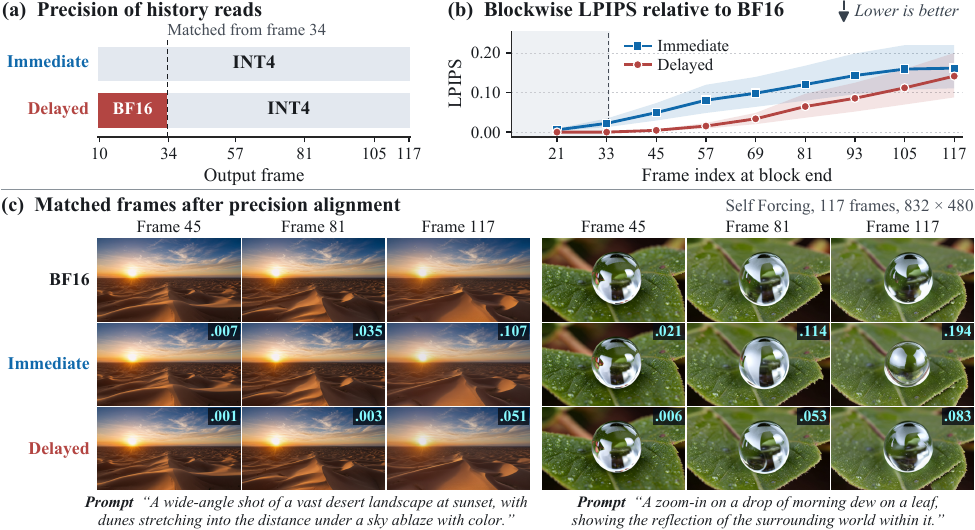}
\caption{\textbf{Early precision affects later frames.} (a) Both schedules peak at 984.02~MiB and read four-bit (INT4) history from frame 34. (b) Each point gives mean LPIPS for the block ending at the indicated frame, with pointwise 95\% intervals over 32 inputs. (c) The examples rank 16th and 13th by mean LPIPS reduction over frames 34--117. Labels show per-frame LPIPS.}
\label{fig:early}
\end{figure*}

The model reads the cache both to denoise each block and to compute the states it writes back. We delay four-bit quantization from the first to the third write, fixing the quantizer, peak cache size, and sampling noise. Both schedules read four-bit history from frame 34 onward. Over frames 34--117, the delay lowers mean LPIPS relative to BF16 from .11614 to .06532 across 32 paired inputs (\fig{early}).

Space per block continues to shrink after compression begins. A 0.96~GiB cache holds eight bits per symbol after the third and fourth writes but only 4.23 on average after the ninth (\tbl{planes}). Progressive coding lets us reclaim space by truncating bitstreams without requantizing earlier blocks.

To decide what a short prefix should preserve, we measure how well one latent frame predicts the next at corresponding positions. Across four Self Forcing layers, the first three bits of an eight-bit symbol account for 89.1\% of the prediction gain, which varies widely by channel (\fig{signal}).

\textbf{PaceKV} stores $X$ in BF16 until the next write would exceed the budget. It then encodes each block into a bitstream that can be truncated as the cache grows (\fig{overview}). The encoder selects how many leading bits to code jointly for each channel. A short prefix yields a joint estimate across frames. A complete joint path recovers each frame's leading bits exactly, and further bits refine each frame independently. The original projections reconstruct keys and values from the decoded activations.

On Self Forcing, PaceKV-A reduces peak cache memory from 6.427 to 2.008~GiB and raises peak signal-to-noise ratio (PSNR) from 33.81 to 38.34~dB relative to QVG-Pro (\fig{front}, \tbl{main}). On one RTX~4090, PaceKV-D uses 43.7\% less peak GPU memory than BF16 during 117-frame generation at 10.6\% higher latency (\tbl{efficiency}).

\textbf{Contributions.}\par\nopagebreak[4]
\begin{enumerate}
\item \textbf{Early precision and temporal dependence.} We show that higher precision on early reads can improve later frames even when peak cache size and subsequent read precision match. We quantify how predictability across frames varies by bit and channel.
\item \textbf{Progressive coding of shared activations.} PaceKV encodes each version of a block at most once. The same bitstream supports joint reconstruction from short prefixes and exact recovery of each frame's leading bits from longer ones.
\item \textbf{Fidelity and memory use.} We evaluate three backbones and measure memory and latency on a single consumer GPU. At matched peak cache sizes, PaceKV-D lowers final-block LPIPS relative to XQuant-2 by 70.2\% on 717-frame Self Forcing videos and 26.5\% on 509-frame Wan WorldPlay videos.
\end{enumerate}

\section{Related Work}\label{sec:related}
\key{Autoregressive video diffusion}
Diffusion Transformers process video as spatiotemporal tokens \citep{dit,wan}. Causal attention, frame-dependent noise schedules, and distillation enable blockwise generation \citep{forcing,causalvideo,causal}. Self Forcing trains the model on its own generated history \citep{selfforcing}. LongCat-Video and WorldPlay repeatedly access past blocks for long videos and interactive camera control, respectively \citep{longcat,worldplay}.

\key{KV compression and rematerialization}
Fused attention reduces memory traffic \citep{attention,flash}. Sliding windows and eviction restrict access to history \citep{stream,h2o}. Quantizers exploit channel statistics, outliers, or rotations while retaining all positions \citep{kivi,kvquant,qua}. XQuant reconstructs keys and values from quantized projection inputs \citep{xquant}. We study how the precision of these inputs should evolve during video generation.

\key{Video cache compression}
Quant VideoGen (QVG) clusters keys and values separately and quantizes the residuals \citep{qvg}. CORAL-KV predicts keys and values across layers, TempoKV uses temporal prediction, and TRQ fits rotations between frames \citep{coral,tempo,trq}. VAR-Q quantizes by channel and block \citep{varq}. NanoKV stores cluster centers and low-bit residual coefficients \citep{nano}. \mbox{TimeRipple} and Kaleido exploit spatiotemporal correlations and shared high bits to reuse computation \citep{timeripple,kaleido}. We use bitwise predictability across frames to guide coding before the KV projections.

\key{Progressive precision and embedded coding}
Successive refinement and embedded codes support decoding at multiple rates \citep{successive,ezw,mrq}. PM-KVQ progressively reduces precision during long reasoning chains and allocates bits across layers \citep{pm}. In video generation, SuBitKV adds temporary residual refinements to a persistent vector-quantized KV cache and reports lower final-block LPIPS even after removing them \citep[Fig.~7(c)]{subit}. We vary the timing of the first lossy write while holding the quantizer and peak cache size fixed. PaceKV reconstructs multiple frames jointly from truncated bitstreams of shared activations.

\section{Motivation and Observations}\label{sec:signal}

\subsection{Shared Activations for KV Reconstruction}\label{sec:shared}
At layer $\ell$, the key and value projections for block $t$ share an input $X_{\ell,t}\in\mathbb{R}^{F\times S\times d}$ with $F$ latent frames, $S$ spatial positions, and $d$ channels. Given position $p$ and condition $u$, both projections are deterministic functions of $X$.
\begin{equation}
 K=\mathcal K_{\ell,p,u}(X),\qquad V=\mathcal V_{\ell,p,u}(X).
 \label{eq:shared}
\end{equation}
These maps include normalization, positional transforms, and camera conditioning where applicable. Let $d_K$ and $d_V$ denote the total key and value widths across all branches. At equal precision, $X$ occupies a fraction $d/(d_K+d_V)$ of the KV payload. In Self Forcing, $d_K=d_V=d$. At 117 frames, caching $X$ in BF16 halves peak cache memory from 7.230 to 3.615~GiB and reproduces every latent and RGB frame exactly on all 32 inputs.

\begin{figure*}[t]
\centering
\picturefile[.97]{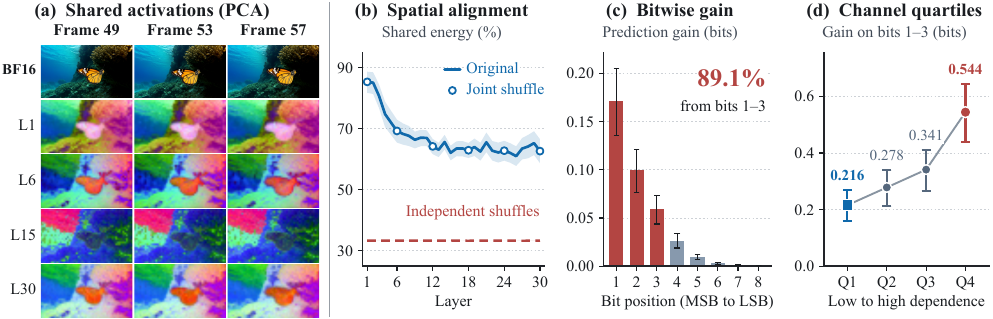}
\caption{\textbf{Temporal structure in shared activations.} (a) Frames share a principal component analysis (PCA) basis and color scale within each layer. (b) Common temporal energy. (c) Prediction gain by bit, most to least significant (MSB to LSB). (d) Gain for the leading bits by channel quartile. Shading and bars show pointwise 95\% intervals over videos (\app{signal}).}
\label{fig:signal}
\end{figure*}

\subsection{Early Precision Affects Later Frames}\label{sec:early}
We compare two quantization schedules on 32 paired Self Forcing inputs. Both quantize $X$ to four bits per scalar in groups of up to 128 tokens per channel and peak at 984.02~MiB. The immediate schedule quantizes each block on arrival. The delayed schedule keeps the first two blocks in BF16, quantizes all three separately at the third write, then quantizes each new block on arrival.

From frame 34, both schedules read four-bit history. Over these 84 frames, the delay lowers mean LPIPS to BF16 by \textbf{43.8\%}, from .11614 to .06532 (\fig{early}).

At two bits, the cache holds one BF16 block. A delay of one write reduces LPIPS by \textbf{16.2\%}, from .19705 to .16505 over frames 22--117 (\app{time}). The two runs inherit different histories even after read precision matches.

\subsection{Temporal Dependence in Shared Activations}\label{sec:temporal}
We measure how well one latent frame predicts individual bits of $X$ at corresponding positions in the next frame.

\key{Spatial correspondence}
For spatially centered frames $Z_f$, we measure the energy fraction in the common component
\begin{equation}
 \eta=\frac{\|\sum_{f=1}^{F} Z_f\|_F^2}
 {F\sum_{f=1}^{F}\|Z_f\|_F^2}.
 \label{eq:energy}
\end{equation}
Across 30 layers and nine writes on 32 BF16 trajectories, $\eta=66.0\%$. A shared spatial permutation preserves $\eta$. Independent permutations reduce it to $33.3\%$, the expected $1/F$ when cross terms vanish (\fig{signal}a,b).

\key{Bit significance and channel dependence}
We predict bit $j$ of an eight-bit symbol from its first $j-1$ bits (Eq.~\eqref{eq:scalar}). The gain is the drop in held-out log loss when we also supply the first $j$ bits at the same position in the preceding frame.

Across layers 1, 6, 15, and 30, the first three bits account for 0.3300 of the 0.3702 bits of prediction gain (89.1\%). Independent permutations reduce their gain to 0.00046 bits. In each of four folds, we rank channels on 24 videos and evaluate on the remaining eight. The gain for the leading bits is 0.5444 bits in the top quartile and 0.2156 bits in the bottom quartile (\fig{signal}c,d). This motivates choosing the joint coding depth per channel.

\begin{figure*}[t]
\centering
\picturefile[.96]{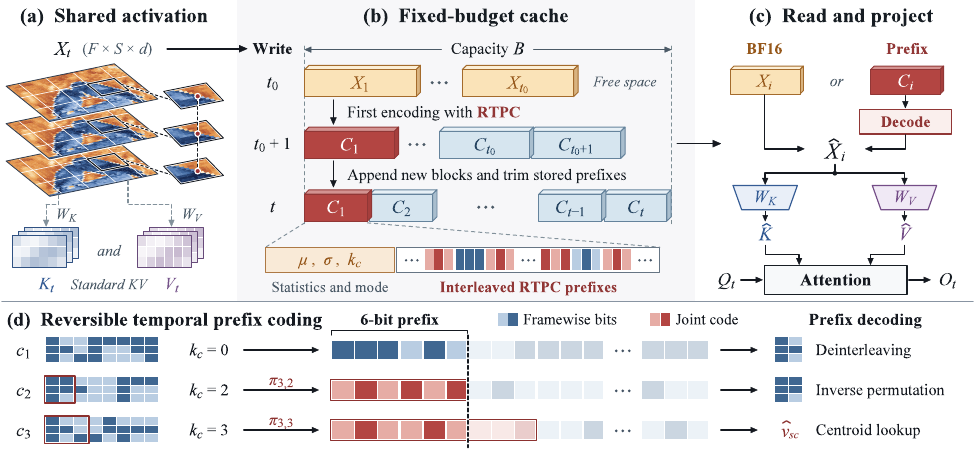}
\caption{\textbf{PaceKV and reversible temporal prefix coding (RTPC).} (a) Red dots mark the same position in three latent frames. (b) We retain BF16 activations until the next write would exceed $B$, then interleave planes in a fixed channel order (here $c_2,c_1,c_3$). Dark and light cells denote 1 and 0. (c) Each read uses the original projections. (d) Six bits recover two bits per frame by deinterleaving $c_1$ or inverting the permutation for $c_2$. For $c_3$, the partial path yields a three-frame centroid.}
\label{fig:overview}
\end{figure*}

\section{Method}\label{sec:method}
PaceKV adjusts prefix lengths as the cache grows. Reversible temporal prefix coding (RTPC) determines what each prefix preserves (\fig{overview}).

\subsection{Writing and Reading Shared Activations}
The model denoises block $t$ from noise $\epsilon_t$ given history $\widehat H_{<t}$ and conditions $u_t$, then computes $X_t$ for write-back.
\begin{equation}
\begin{aligned}
 z_t &= G_\theta(\epsilon_t,\widehat H_{<t},u_t),\\
 X_t &= W_\theta(z_t,\widehat H_{<t},u_t).
\end{aligned}
\label{eq:rollout}
\end{equation}
History influences $X_t$ through $z_t$ and directly at write-back. Both stages use Eq.~\eqref{eq:shared} to reconstruct keys and values at each layer and release them after attention.

\subsection{Allocating a Fixed Byte Budget}
Let $B$ be the cache budget in bytes and $I$ the fixed cost of indices and shared tables. A BF16 block costs $R=2LFSd$ bytes across $L$ layers. For Self Forcing and Wan, the allowance per block and initial BF16 capacity are
\begin{equation}
 b_t=(B-I)/t,\qquad t_0=\lfloor(B-I)/R\rfloor .
 \label{eq:budget}
\end{equation}
HY also reserves space for each block's positional and camera data (\app{system}). We keep $t_0$ blocks in BF16. At write $t_0+1$, we encode each resident block and the incoming block separately. For 117-frame Self Forcing videos, tier D holds one 411.33~MiB block in 520.59~MiB.

Per layer and block, $Fd$ BF16 mean--scale pairs occupy $4Fd$ bytes. A bit plane spans $S$ positions of one channel and costs $U=\lceil S/8\rceil$ bytes. The number of planes that fit is
\begin{equation}
 n_t=\min\left\{8Fd,\left\lfloor\frac{b_t/L-4Fd}{U}\right\rfloor\right\}.
 \label{eq:planes}
\end{equation}
After the first lossy write, $n_t$ never increases. We discard excess planes without requantization and encode only new or refreshed activations (Algorithm~\ref{alg:cache}).

The target length sets $B$ for evaluation (\app{baselines}). Given $B$, the online policy uses only the current block count, without knowing the final length.

\subsection{Reversible Temporal Prefix Coding}\label{sec:rtpc}
\key{Framewise symbols}
Let $\mu_{fc}$ and $\sigma_{fc}$ be the spatial mean and centered root mean square of channel $c$ in frame $f$. For $v_{fsc}=(x_{fsc}-\mu_{fc})/\max(\sigma_{fc},10^{-20})$, we compute
\begin{equation}
 q_{fsc}=\min\{255,\lfloor256\,\mathrm{sigmoid}(v_{fsc})\rfloor\}.
 \label{eq:scalar}
\end{equation}
Each prefix defines a scalar interval. The framewise decoder takes the conditional mean of a standard normal variable over this interval and restores the scale and mean.

\begin{table*}[!t]
\caption{\textbf{Peak cache memory and fidelity to BF16.} Each ratio is the BF16 KV peak divided by the method's peak. We count uncompressed blocks and metadata. For HY, we sum across both GPUs at each step before taking the peak. Tail LPIPS covers the last 30 frames. \textbf{Bold} marks the best ratio and fidelity per backbone. Triangles show PSNR gains (\textcolor{gainblue}{$\blacktriangle$}, dB) and LPIPS reductions (\textcolor{gainblue}{$\blacktriangledown$}, \%) for C vs.\ XQuant-4 and D vs.\ XQuant-2 at peak sizes matched within 0.3\%.}
\label{tab:main}
\tabsetup\renewcommand{\arraystretch}{.96}
\starttab{lrrrrrr}
Method & Peak (GiB)\dn & Ratio\up & \multicolumn{1}{c}{PSNR (dB)\up} & SSIM\up & \multicolumn{1}{c}{LPIPS\dn} & Tail LPIPS\dn\\
\midrule
\bandhead{7}{Self Forcing\quad 117 frames\quad $N=128$}
BF16 KV&7.230&1.00\(\times\)&\NA\psgain{}&\NA&\NA\lpdrop{}&\NA\\
KIVI-2&1.359&5.32\(\times\)&17.92\psgain{}&.6659&.21014\lpdrop{}&.28178\\
QVG&6.427&1.12\(\times\)&28.69\psgain{}&.9478&.02615\lpdrop{}&.09413\\
QVG-Pro&6.427&1.12\(\times\)&33.81\psgain{}&.9748&.01083\lpdrop{}&.03900\\
VAR-Q-4&1.812&3.99\(\times\)&18.83\psgain{}&.6781&.21990\lpdrop{}&.34373\\
VAR-Q-6&2.942&2.46\(\times\)&24.05\psgain{}&.8514&.08929\lpdrop{}&.14870\\
XQuant-4&0.961&7.52\(\times\)&23.77\psgain{}&.8474&.09518\lpdrop{}&.15644\\
XQuant-2&0.509&14.20\(\times\)&18.20\psgain{}&.6775&.19631\lpdrop{}&.26813\\
\specialrule{.3pt}{.95pt}{1.1pt}
\ours\tier{A}&2.008&3.60\(\times\)&\textbf{38.34}\psgain{}&\textbf{.9835}&\textbf{.00875}\lpdrop{}&\textbf{.02872}\\
\ours\tier{B}&1.446&5.00\(\times\)&33.33\psgain{}&.9582&.02478\lpdrop{}&.06614\\
\ours\tier{C}&0.960&7.53\(\times\)&29.23\psgain{5.46}&.9356&.03788\lpdrop{60.2}&.08924\\
\ours\tier{D}&0.508&14.22\(\times\)&23.03\psgain{4.83}&.8605&.08566\lpdrop{56.4}&.21214\\
\ours\tier{E}&0.301&\textbf{24.00\(\times\)}&19.26\psgain{}&.7519&.17634\lpdrop{}&.38671\\
\bandhead{7}{Wan WorldPlay\quad 173 frames\quad $N=128$}
BF16 KV&12.085&1.00\(\times\)&\NA\psgain{}&\NA&\NA\lpdrop{}&\NA\\
KIVI-2&2.266&5.33\(\times\)&16.11\psgain{}&.6520&.30015\lpdrop{}&.41228\\
QVG&8.143&1.48\(\times\)&15.83\psgain{}&.6200&.37344\lpdrop{}&.51541\\
QVG-Pro&10.819&1.12\(\times\)&17.99\psgain{}&.7178&.22237\lpdrop{}&.35220\\
VAR-Q-4&3.035&3.98\(\times\)&17.56\psgain{}&.7001&.25196\lpdrop{}&.37061\\
VAR-Q-6&4.923&2.45\(\times\)&19.40\psgain{}&.7711&.17407\lpdrop{}&.30093\\
XQuant-4&1.607&7.52\(\times\)&19.12\psgain{}&.7616&.18297\lpdrop{}&.30999\\
XQuant-2&0.851&14.19\(\times\)&15.49\psgain{}&.6271&.31190\lpdrop{}&.43586\\
\specialrule{.3pt}{.95pt}{1.1pt}
\ours\tier{A}&3.626&3.33\(\times\)&\textbf{34.14}\psgain{}&\textbf{.9745}&\textbf{.01393}\lpdrop{}&\textbf{.06063}\\
\ours\tier{B}&2.417&5.00\(\times\)&25.44\psgain{}&.9010&.06710\lpdrop{}&.18353\\
\ours\tier{C}&1.605&7.53\(\times\)&23.47\psgain{4.36}&.8707&.08994\lpdrop{50.8}&.21523\\
\ours\tier{D}&0.850&14.22\(\times\)&21.03\psgain{5.54}&.8181&.13232\lpdrop{57.6}&.28810\\
\ours\tier{E}&0.504&\textbf{24.00\(\times\)}&18.47\psgain{}&.7463&.21307\lpdrop{}&.42810\\
\bandhead{7}{HY-WorldPlay\quad 285 frames\quad $N=32$}
BF16 KV&87.407&1.00\(\times\)&\NA\psgain{}&\NA&\NA\lpdrop{}&\NA\\
KIVI-2&16.389&5.33\(\times\)&16.83\psgain{}&.6566&.35984\lpdrop{}&.47154\\
QVG&18.076&4.84\(\times\)&16.65\psgain{}&.6316&.39963\lpdrop{}&.53526\\
QVG-Pro&26.031&3.36\(\times\)&20.50\psgain{}&.7738&.19866\lpdrop{}&.27766\\
VAR-Q-4&21.908&3.99\(\times\)&20.95\psgain{}&.7837&.17602\lpdrop{}&.24399\\
VAR-Q-6&35.565&2.46\(\times\)&23.16\psgain{}&.8459&.13582\lpdrop{}&.16245\\
XQuant-4&6.018&14.52\(\times\)&22.84\psgain{}&.8383&.13696\lpdrop{}&.18237\\
XQuant-2&3.287&26.59\(\times\)&16.92\psgain{}&.6537&.31224\lpdrop{}&.40575\\
\specialrule{.3pt}{.95pt}{1.1pt}
\ours\tier{C}&6.017&14.53\(\times\)&\textbf{27.33}\psgain{4.49}&\textbf{.9246}&\textbf{.06926}\lpdrop{49.4}&\textbf{.12458}\\
\ours\tier{D}&3.285&\textbf{26.61\(\times\)}&23.36\psgain{6.44}&.8638&.11619\lpdrop{62.8}&.22328\\
 
\stoptab
\end{table*}

\key{A permutation of high-bit tuples}
At position $s$ in channel $c$, let $h_k$ concatenate the leading $k$ bits per frame and $u_j$ collect bit $j$ in frame order. For depth $k_c\in\{0,2,3\}$, we form
\begin{equation}
 C_{sc}=\pi_{F,k_c}(h_{k_c})\,\Vert\,u_{k_c+1}\,\Vert\,\cdots\,\Vert\,u_8 .
 \label{eq:stream}
\end{equation}
When $k_c=0$, the first term is empty, giving framewise interleaving. Otherwise, $\pi_{F,k}$ maps each tuple to a distinct path in a balanced binary tree shared across layers. We build one tree per $(F,k)$ from a Gaussian temporal prior with correlation $\rho=0.60$ for all backbones. Each split minimizes weighted distortion over candidate partitions with equal leaf counts (Algorithm~\ref{alg:tree}).

\key{Prefix decoding}
For $r<Fk_c$ bits per position and channel, the decoder estimates all $F$ activations using the weighted centroid of the descendant leaves. At $r\ge Fk_c$, the inverse permutation recovers each frame's $k_c$ leading bits. The suffix follows framewise order, so decoding matches framewise interleaving exactly.

For $F=k_c=3$, six bits identify a subtree with eight leaves. Its centroid estimates all three activations. Nine bits recover each frame's three leading bits.

\key{Channel-wise depth selection}
Let $D_c(k,b)$ be the total squared error over frames and positions in channel $c$ after decoding $Fb$ bits per position at depth $k$. We select
\begin{equation}
\begin{aligned}
 \mathcal A_c&=\{k\in\{0,2,3\}\mid D_c(k,b)\le D_c(0,b)\\
 &\hspace{96pt}\text{for }b=1,2\},\\
 k_c&=\arg\min_{k\in\mathcal A_c}\sum_{b=1}^2D_c(k,b).
\end{aligned}
 \label{eq:select}
\end{equation}
We compute errors once per block. Depth zero is always feasible, and ties favor smaller depths. The trees stay fixed. Wan and HY share four-frame tables (\tbl{tree}).

\subsection{Packing and Parallel Access}
Each round writes $F$ consecutive planes per channel in a fixed permuted order. Write $n_t=aFd+b$ with $0\le b<Fd$. A channel of zero-based rank $j_c$ receives
\begin{equation}
 r_c=aF+\min\{F,\max(0,b-Fj_c)\}.
 \label{eq:read}
\end{equation}
The decoder processes positions in parallel. Two sign bits in the stored scales identify the joint depth (\app{code}).

\section{Experiments}\label{sec:exp}
\subsection{Evaluation Protocol}\label{sec:protocol}
We use Movie Gen Video Bench prompts for Self Forcing \citep{movie} and images with camera trajectories for Wan WorldPlay (Wan) and HY-WorldPlay (HY) \citep{worldplay}. All methods retain the full history and use the same conditions, sampling noise, and decoder as the BF16 reference.

\begin{table*}[!t]
\caption{\textbf{Precision allocation and temporal coding.} LPIPS over the main interval and last 30 frames (tail) for 32 paired inputs per comparison. (a) Self Forcing (SF), 117 frames. XQuant uses four bits at C and two at D. The horizontal line separates the two quantizers. (b) Plane counts and channel order match at every write. Bold marks column minima, including ties.}
\label{tab:abl}
\tabsetup
\starttab{lrrrr}
\bandhead{5}{(a) First quantization and subsequent allocation}
&\multicolumn{2}{c}{Tier C budget}&\multicolumn{2}{c}{Tier D budget}\\
\cmidrule(lr){2-3}\cmidrule(lr){4-5}
Representation and schedule & Main\dn & Tail\dn & Main\dn & Tail\dn\\
\midrule
XQuant, immediate&.09341&.15743&.18029&.25097\\
XQuant, delayed&.05081&.11876&.14671&.22980\\
\midrule
Framewise, final length from first encoding&.06310&.13804&.24119&.37813\\
Framewise, progressive truncation&\textbf{.04010}&\textbf{.10018}&.09087&.22515\\
\ours\textbf{PaceKV}&\textbf{.04010}&\textbf{.10018}&\textbf{.08816}&\textbf{.21544}\\
\stoptab\par\smallskip
\starttab{lrrrrrrrr}
\bandhead{9}{(b) High-bit coding under progressive allocation}
&\multicolumn{2}{c}{SF 117, D}&\multicolumn{2}{c}{SF 117, E}&\multicolumn{2}{c}{SF 717, D}&\multicolumn{2}{c}{Wan 509, D}\\
\cmidrule(lr){2-3}\cmidrule(lr){4-5}\cmidrule(lr){6-7}\cmidrule(lr){8-9}
Joint depth & Main\dn & Tail\dn & Main\dn & Tail\dn & Main\dn & Tail\dn & Main\dn & Tail\dn\\
Framewise $k=0$&.09087&.22515&.18184&.42787&.04428&.08284&.20025&.33512\\
Fixed $k=3$&.08913&.21887&.16620&.37266&.04294&.07302&.19898&.32722\\
\ours\textcolor{paperred}{\textbf{Per-channel}}&\textbf{.08816}&\textbf{.21544}&\textbf{.16331}&\textbf{.36901}&\textbf{.04239}&\textbf{.06965}&\textbf{.19735}&\textbf{.31380}\\
 
\stoptab
\end{table*}

\begin{table*}[!t]
\caption{\textbf{Long-horizon generation.} We evaluate 32 uninterrupted videos per backbone. Peak denotes cache memory (GiB), PSNR is in dB, and tail LPIPS covers the last 30 frames. Bold marks column optima.}
\label{tab:horizon}
\tabsetup\setlength{\tabcolsep}{2pt}
\starttab{lrrrrrrrrrr}
&\multicolumn{5}{c}{Self Forcing, 717 frames}&\multicolumn{5}{c}{Wan WorldPlay, 509 frames}\\
\cmidrule(lr){2-6}\cmidrule(lr){7-11}
Method&Peak\dn&PSNR\up&SSIM\up&LPIPS\dn&Tail\dn&Peak\dn&PSNR\up&SSIM\up&LPIPS\dn&Tail\dn\\
QVG&11.963&21.33&.7874&.15218&.18191&16.415&15.69&.5462&.52391&.60392\\
QVG-Pro&14.110&25.88&.8736&.07307&.07738&25.781&17.31&.6282&.35797&.40439\\
VAR-Q-4&11.880&17.49&.6336&.34287&.38096&9.408&17.45&.6339&.35622&.39459\\
VAR-Q-6&19.286&23.13&.8148&.11315&.11246&15.262&18.74&.6808&.29321&.32265\\
XQuant-2&3.337&17.89&.6744&.23248&.23934&2.639&15.32&.5582&.40774&.43092\\
\ours\tier{C}&6.295&\textbf{40.19}&\textbf{.9864}&\textbf{.00612}&\textbf{.00675}&4.976&\textbf{25.54}&\textbf{.8621}&\textbf{.11071}&\textbf{.17259}\\
\ours\tier{D}&\textbf{3.333}&29.29&.9259&.04239&.06965&\textbf{2.634}&21.93&.7729&.19735&.31380\\
 
\stoptab
\end{table*}

We score each video from the first block that reads history through the final frame. We pool squared RGB errors per video for PSNR and average framewise structural similarity (SSIM) \citep{ssim} and learned perceptual image patch similarity (LPIPS) \citep{lpips}. Videos have equal weight. The \emph{tail} spans the last 30 frames. The \emph{final block} spans 12 frames for Self Forcing and 16 for Wan and HY (\app{protocol}).

We compare against KIVI-2, QVG, QVG-Pro, VAR-Q, and per-channel XQuant. PaceKV's budget decreases from tier A to E. Peak cache memory includes uncompressed blocks and metadata (Appendices~\ref{app:baselines} and~\ref{app:system}).

\subsection{Fidelity Across Memory Budgets}
\key{Matched peak cache sizes}
PaceKV-C and PaceKV-D match the peak cache sizes of XQuant-4 and XQuant-2, respectively, to within 0.3\%. The respective LPIPS reductions are \textbf{49.4--60.2\%} and \textbf{56.4--62.8\%} (\tbl{main}, \tbl{shortpairs}). PaceKV-D improves all three fidelity metrics over XQuant-2 on 127/128 Self Forcing, 128/128 Wan, and 31/32 HY inputs. Figures~\ref{fig:local} and~\ref{fig:camera} illustrate local detail and camera revisits.

\key{Projected KV baselines}
Relative to VAR-Q-6, PaceKV-C reduces peak cache memory by 67.4\% on both Self Forcing and Wan, with PSNR gains of 5.18 and 4.07~dB, respectively. On HY, it saves 83.1\% and gains 4.18~dB.

Relative to QVG-Pro, PaceKV-A raises PSNR from 33.81 to 38.34~dB on Self Forcing while using 68.7\% less peak cache memory. On Wan and HY, PaceKV-C saves 85.2\% and 76.9\% over QVG-Pro and gains 5.48 and 6.83~dB, respectively.

\key{Video quality}
On Self Forcing and Wan, PaceKV-D scores within 0.3 points of BF16 on VBench subject and background consistency (\tbl{quality}).

\subsection{Precision Allocation and Temporal Coding}\label{sec:abl}
\key{Allocation after the first lossy write}
We fix the initial BF16 phase, framewise quantizer, and final prefix length (\tbl{abl}a). Retaining longer prefixes while space permits reduces mean LPIPS by \textbf{36.5\%} at tier C and \textbf{62.3\%} at tier D compared with using the final length from the first encoding.

Both PaceKV and delayed XQuant first read compressed history at frame 34 for tier C and frame 22 for tier D. Over the main interval, PaceKV reduces LPIPS relative to delayed XQuant by 21.1\% and 39.9\%, respectively (\tbl{progressive}).

\begin{figure*}[!t]
\centering
\picturefile[.98]{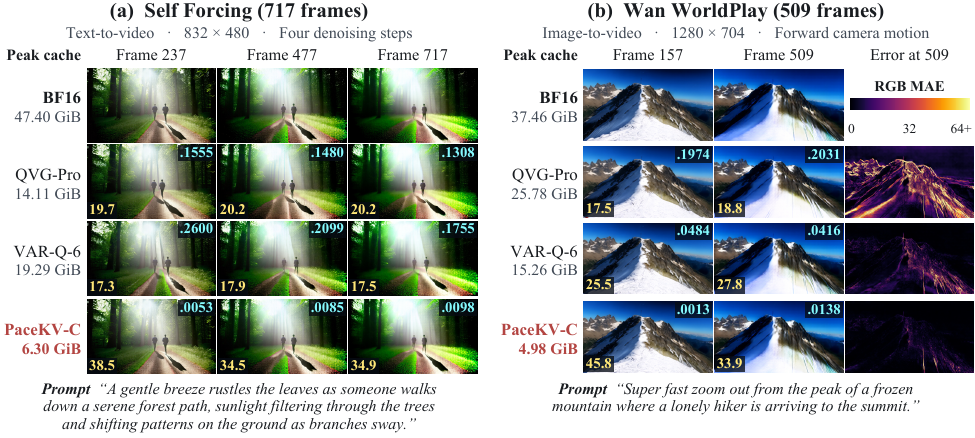}
\caption{\textbf{Long-horizon fidelity.} (a) Two people walking through a forest. (b) A mountain ridge under forward camera motion. The last column in (b) maps mean absolute RGB error (MAE) at frame 509. Yellow and cyan show full-frame PSNR (dB) and LPIPS.}
\label{fig:long}
\end{figure*}

\begin{table*}[!t]
\caption{\textbf{Generation-stage memory and latency on a single RTX~4090.} We evaluate Self Forcing on 16 inputs at $832\times480$ for 117 frames. Measurements start after text encoding and noise initialization and end after video decoding.}
\label{tab:efficiency}
\tabsetup
\renewcommand{\arraystretch}{1.08}
\starttab{lccccc}
Method&Peak cache (GiB)\dn&Peak GPU memory (GiB)\dn&Time (s)\dn&Frames/s\up&Time vs.\ BF16\dn\\
\midrule
BF16 KV&7.230&12.59&\textbf{24.29}&\textbf{4.82}&\textbf{1.000\(\times\)}\\
QVG&6.427&10.68&24.91&4.70&1.025\(\times\)\\
QVG-Pro&6.427&10.68&25.33&4.62&1.043\(\times\)\\
XQuant-2&0.509&\textbf{7.08}&28.09&4.17&1.156\(\times\)\\
\ours\tier{C}&0.960&\textbf{7.08}&26.90&4.35&1.107\(\times\)\\
\ours\tier{D}&\textbf{0.508}&\textbf{7.08}&26.88&4.35&1.106\(\times\)\\
 
\stoptab
\end{table*}

\key{Temporal coding at short prefixes}
We match plane counts and channel order at every write (\tbl{abl}b). RTPC and framewise coding agree once the prefix contains the complete joint path. At tier C, we verified pixel-for-pixel agreement on all 128 Self Forcing inputs at 117 frames (\app{order}). At tier E, some paths are incomplete, and RTPC lowers tail LPIPS from .42787 to .36901 (\tbl{modes}). At tier D, RTPC lowers tail LPIPS relative to framewise coding by \textbf{15.9\%} on 717-frame Self Forcing videos and \textbf{6.4\%} on 509-frame Wan videos (\app{long}).

\subsection{Long-Horizon Generation}\label{sec:length}
We average LPIPS for each block over 32 videos per backbone. At matched peak cache sizes, PaceKV-D has lower mean LPIPS than XQuant-2 in every scored block (\fig{curve}, \tbl{longpairs}). Final-block LPIPS falls by \textbf{70.2\%} on Self Forcing and \textbf{26.5\%} on Wan (\tbl{longtail}).

Relative to QVG-Pro, PaceKV-C reduces peak cache memory by 55.4\% and LPIPS by 91.6\% on Self Forcing. On Wan, the reductions are 80.7\% and 69.1\%, respectively. Relative to VAR-Q-6, it saves 67.4\% of peak cache memory on both backbones and gains 17.06~dB on Self Forcing and 6.81~dB on Wan (\tbl{horizon}).

\fig{long} shows changes in forest lighting and mountain ridges. \fig{varqual} compares all configurations on two additional inputs.

\subsection{Memory and Latency on a Single GPU}\label{sec:deploy}
PaceKV trades computation for memory by decoding activations and recomputing keys and values at each layer. Measurements start after text encoding and noise initialization and end after video decoding (\tbl{efficiency}). For 117 frames on one RTX~4090, PaceKV-D reduces peak GPU memory during this stage from 12.59 to 7.08~GiB (\textbf{43.7\%}) relative to BF16. Latency increases from 24.29 to 26.88~s (\textbf{10.6\%}).

For the full pipeline at 117 frames, all six methods peak at 13.71~GiB during text encoding. At 237 frames, peak GPU memory reaches 22.14~GiB for BF16 and 13.72~GiB for PaceKV-D. Tiers C and D also complete 477 frames with full history (\tbl{fullpeak}, \tbl{phases}).

\section{Conclusion}
At a fixed peak cache size, preserving higher precision early in generation can improve the fidelity of later frames even when subsequent reads use the same bit width. PaceKV retains shared activations at high precision while space permits and reclaims memory by truncating their bitstreams as the history grows. Jointly coding the leading bits across frames improves fidelity when only short prefixes remain. Across three backbones, PaceKV improves the trade-off between cache memory and fidelity without training or calibration. Two directions for future work are to fuse decoding, reprojection, and attention and to test whether the memory savings enable larger batches and higher throughput.

\section*{Reproducibility Statement}
\app{code} describes both algorithms and the codebook construction. Appendices~\ref{app:protocol}, \ref{app:baselines}, and~\ref{app:system} detail the generation settings, metrics, baselines, and memory accounting. We will release the PaceKV source code.

\clearpage
\section*{Impact Statement}
Reducing the memory needed for long video generation could make interactive simulation and creative tools accessible on less expensive hardware. The same efficiency gains could lower the cost of producing deceptive footage or depicting people without consent. Compressed generators can also retain biases and artifacts of the original model. Systems that rely on provenance signals should test whether those signals survive changes to the generation pipeline.

\section*{AI Disclosure Statement}
Generative AI tools assisted us in reviewing related work, refining research hypotheses, developing the coding framework and its mathematical formulation, and designing experiments. We also used these tools to support implementation and debugging, experimental execution, interpretation of results, preparation of figures and tables, and manuscript drafting, translation, and revision.

The visual examples were produced by the video generation models under evaluation, and quantitative metrics were computed from recorded experimental outputs. Verification procedures included matched-noise comparisons, exact reconstruction tests, cross-checks of reported metrics and memory accounting against experimental records, and bibliographic checks. The authors take full responsibility for the scientific claims, experimental results, references, and all other content of this work.

\AddToHookNext{shipout/after}{\balance}
\bibliography{references}
\bibliographystyle{icml2027}

\clearpage
\nobalance
\appendix
\onecolumn
\counterwithin{table}{section}
\counterwithin{figure}{section}
\renewcommand{\thetable}{\Alph{section}\arabic{table}}
\renewcommand{\thefigure}{\Alph{section}\arabic{figure}}
\renewcommand{\theHtable}{appendix.\Alph{section}.\arabic{table}}
\renewcommand{\theHfigure}{appendix.\Alph{section}.\arabic{figure}}
\section{Cache Operations and Temporal Codebooks}\label{app:code}
\subsection{Online Cache Management}
Algorithm~\ref{alg:cache} stores the activations from Eq.~\eqref{eq:rollout} for use by later blocks. Denoising and write-back use the same read operation. For HY, the budget also accounts for per-block metadata (\app{system}).

\begin{algorithm}[H]
\caption{PaceKV cache update and retrieval}\label{alg:cache}
\small\begin{algorithmic}[1]
\REQUIRE Byte cap $B$, fixed overhead $I$, BF16 block size $R$, and tables from Algorithm~\ref{alg:tree}.
\STATE Initialize $H\gets\varnothing$ and $t_0\gets\lfloor(B-I)/R\rfloor$.
\FUNCTION{\textsc{Write}$(H,X)$}
    \STATE $t\gets |H|+1$.
    \IF{$t\le t_0$}
        \STATE Append the incoming BF16 activation $X$ to $H$ and \textbf{return} $H$.
    \ENDIF
    \STATE Compute $n_t$ by Eqs.~\eqref{eq:budget} and~\eqref{eq:planes}. If $n_t<1$, report insufficient capacity.
    \FOR{each encoded block in $H$}
        \STATE Discard planes after $n_t$ in every layer, retaining the means, scales, and depth tags.
    \ENDFOR
    \FOR{each unencoded block in $H$ and the incoming block $X$}
        \FOR{each layer $\ell$}
            \STATE Compute $\mu,\sigma$ and the eight-bit symbols $q$ by Eq.~\eqref{eq:scalar}.
            \STATE Choose $k_c$ once per channel by Eq.~\eqref{eq:select} and form the codewords in Eq.~\eqref{eq:stream}.
            \STATE Store $\mu$, tagged scales, and the first $n_t$ interleaved planes.
        \ENDFOR
        \STATE Replace the BF16 block in $H$ or append the newly encoded block.
    \ENDFOR
    \STATE \textbf{return} $H$.
\ENDFUNCTION
\FUNCTION{\textsc{Read}$(H,i,\ell)$}
    \IF{block $i$ is in BF16}
        \STATE $\widehat X\gets X_{\ell,i}$.
    \ELSE
        \STATE Read each depth $k_c$ and compute prefix length $r_c$ from the stored plane count by Eq.~\eqref{eq:read}.
        \FOR{each channel $c$ and position $s$ in parallel}
            \IF{$r_c<Fk_c$}
                \STATE Look up the centroid at the node indexed by the $r_c$-bit prefix.
            \ELSE
                \STATE Undo the joint permutation if $k_c>0$, deinterleave the suffix, and decode scalar intervals.
            \ENDIF
            \STATE Restore the $F$ entries of $\widehat X$ using the scale magnitudes and means.
        \ENDFOR
    \ENDIF
    \STATE \textbf{return} the keys and values projected from $\widehat X$ using Eq.~\eqref{eq:shared}.
\ENDFUNCTION
\end{algorithmic}
\end{algorithm}

At the first lossy write, the encoder processes all resident blocks and the incoming block. Subsequent writes encode only incoming activations. When a backbone refreshes an entry, its replacement uses the allowance for the current block count.

\subsection{Temporal Codebook Construction}
We use a stationary first-order Gaussian prior. Let $Y_1\sim\mathcal N(0,1)$ and
\begin{equation}
Y_f=\rho Y_{f-1}+\sqrt{1-\rho^2}\,\varepsilon_f,\qquad
\varepsilon_f\overset{\mathrm{iid}}{\sim}\mathcal N(0,1),\qquad \rho=0.60 .\label{eq:prior}
\end{equation}
We use the same $\rho$ for all layers, channels, and backbones and construct the tables without calibration data. Under Eq.~\eqref{eq:scalar}, a scalar prefix of length $k$ and value $j$ represents $[a_j,a_{j+1})$, where $a_0=-\infty$, $a_{2^k}=+\infty$, and $a_j=\log(j/(2^k-j))$ for interior boundaries. Let $C_h$ be the Cartesian product of the $F$ intervals indexed by tuple $h$. We compute
\begin{equation}
 p_h=\Pr(Y\in C_h),\qquad m_h=\mathbb E[Y\mid Y\in C_h].\label{eq:moments}
\end{equation}
\clearpage
We integrate over $[-9,9]$ by propagating first-order conditional densities with 24-point Gauss--Legendre quadrature on each scalar interval. Algorithm~\ref{alg:tree} constructs one table per $(F,k)$ and shares it across layers. Each split assigns the same number of leaves to both children and weights the distortion within each child by $p_h$. We use stable sorting throughout. By symmetry, the root centroid is zero.

\begin{algorithm}[H]
\caption{Construction of reversible temporal prefix codes}\label{alg:tree}
\small\begin{algorithmic}[1]
\REQUIRE Latent group size $F$ and joint depth $k\in\{2,3\}$.
\STATE Compute $(p_h,m_h)$ for each tuple $h\in\{0,\ldots,2^{Fk}-1\}$ by Eqs.~\eqref{eq:prior} and~\eqref{eq:moments}.
\STATE Define $c(S)=\sum_{h\in S}p_hm_h/\sum_{h\in S}p_h$.
\FUNCTION{\textsc{Visit}$(S,w)$}
   \IF{$|S|=1$}
       \STATE For the sole $h\in S$, set $\pi(h)\gets w$, $\pi^{-1}(w)\gets h$ and \textbf{return}.
   \ENDIF
   \STATE Store $c(S)$ at prefix $w$. Initialize the best split cost $J^\star\gets+\infty$.
   \IF{$|S|=2$}
       \STATE Call \textsc{Visit} on the two singleton children in input order, appending $0$ and $1$ to $w$, and \textbf{return}.
   \ENDIF
   \FOR{each coordinate axis, the all-ones direction, and the leading weighted principal direction of $S$}
       \STATE Sort the leaves by projected $m_h$ and split at the median into equal halves $S_0,S_1$.
       \FOR{up to six rounds}
           \STATE $c_i\gets c(S_i)$ for $i=0,1$. Compute $J\gets\sum_{i=0}^1\sum_{h\in S_i}p_h\|m_h-c_i\|_2^2$.
           \STATE If $J<J^\star$, store $(S_0^\star,S_1^\star,J^\star)\gets(S_0,S_1,J)$.
           \STATE Sort $S$ by $p_h(\|m_h-c_0\|_2^2-\|m_h-c_1\|_2^2)$ and split in half. Stop this refinement if unchanged.
       \ENDFOR
   \ENDFOR
   \STATE \textsc{Visit}$(S_0^\star,w\Vert 0)$ and \textsc{Visit}$(S_1^\star,w\Vert 1)$.
\ENDFUNCTION
\STATE Call \textsc{Visit} on all tuples with the empty path. \textbf{Return} $\pi,\pi^{-1}$ and the internal centroids.
\end{algorithmic}
\end{algorithm}

\subsection{Codebook Storage and Channel Metadata}
\begin{table}[H]
\caption{\textbf{Shared RTPC tables.} The forward and inverse permutations use 16-bit entries. Each internal node stores $F$ half-precision coordinates. A prefix of length $r$ and value $v$ indexes entry $2^r+v$. The byte counts include both nonzero depths.}
\label{tab:tree}
\tabsetup
\starttab{crrrr}
Latent frames $F$ & Leaves at $k=2$ & Leaves at $k=3$ & Longest joint path (bits) & Bytes\\
\midrule
2&16&64&6&640\\
3&64&512&9&5,760\\
4&256&4,096&12&52,224\\
\stoptab
\end{table}

We assign channel $997j\bmod d$ to rank $j$. This is a permutation because every tested width $d$ is coprime to 997. Because scales are nonnegative, the sign bits of the first two scales in each channel can encode depths $0,2,3$ as $00,10,11$, respectively. The decoder reads these bits before taking absolute values so it can distinguish positive and negative zero. \tbl{tree} lists the joint tables. Framewise decoding uses a separate scalar table.

\subsection{Exact Recovery of Framewise Prefixes}
Suppose $r=Fk+j$ for $0\le j\le F(8-k)$ and write $j=mF+u$, $0\le u<F$. Inverting the permutation recovers $k$ bits per frame. The remaining $j$ bits give frame $f$ a total prefix length
\begin{equation}
 b_f=k+m+\mathbf{1}[f\le u],\qquad f=1,\ldots,F .
\end{equation}
At the same $r$, the recovered bits and scalar intervals match those of direct framewise interleaving. In particular, $D_c(2,2)=D_c(0,2)$. In addition to the framewise errors, the encoder need only evaluate $D_c(2,1)$, $D_c(3,1)$, and $D_c(3,2)$ to select the depth.

\clearpage
\section{Spatial Correspondence and Bitwise Dependence}\label{app:signal}
\subsection{A permutation baseline for common energy}
We spatially center the activations from 30 layers and nine writes on 32 BF16 Self Forcing trajectories. Let $P_f$ permute the spatial positions in frame $f$ and $T=\sum_f\|Z_f\|_F^2$. Expanding Eq.~\eqref{eq:energy} gives
\begin{equation}
 \eta(P_1,\ldots,P_F)=\frac1F+
 \frac{2}{FT}\sum_{f<g}\langle P_f Z_f,P_g Z_g\rangle_F.
\end{equation}
A common permutation preserves every cross term. With independent uniform permutations, spatial centering gives zero expected cross terms and $\mathbb E[\eta]=1/F$. For each range in \tbl{signal}, we pool energies before computing the ratio, then average over inputs.

\begin{table}[H]
\caption{\textbf{Energy fraction in the common temporal component.} We compare spatial alignments and group the original activations by layer.}
\label{tab:signal}
\tabsetup
\starttab{lrrr}
Alignment & Original & Common shuffle & Independent shuffles\\
\midrule
Layers 1--30 & .66001 & .66001 & .33333\\
\midrule
Layer range & 1--10 & 11--20 & 21--30\\
\midrule
Original & .73764 & .63914 & .63179\\
\stoptab
\end{table}

\subsection{Held-out bit prediction}
We sample layers 1, 6, 15, and 30 at writes 2, 5, and 9, yielding $3\times2\times1{,}560=9{,}360$ adjacent-frame pairs per channel, layer, and video. Let $B_j$ be bit $j$, $Q_j$ the $j$-bit prefix, $Q'_j$ its counterpart in the preceding frame, and $Q_0$ the empty string. In each of four folds, we estimate probabilities on 24 videos with half-count smoothing and evaluate on the other eight.
\begin{equation}
 G_j=\operatorname{mean}_{\mathrm{test}}\log_2
 \frac{\widehat p(B_j\mid Q_{j-1},Q'_j)}
      {\widehat p(B_j\mid Q_{j-1})},\qquad
 R_3=\frac{\sum_{j=1}^{3}G_j}{\sum_{j=1}^{8}G_j}.
\end{equation}
$G_j$ measures the drop in held-out log loss for bit $j$ given the preceding frame. Bits 1--3 account for over 86\% of the gain in each sampled layer (\tbl{prior}). We pool channels within layers to estimate rare low-bit patterns and weight layers and videos equally. The gain for bits 1--3 exceeds that for bits 4--8 by .2897 bits (95\% interval $[.2277,.3479]$, resampling videos with folds and predictors fixed). Independent shuffles reduce the gain for bits 1--3 from .32996 to .00046 bits.

\begin{table}[H]
\caption{\textbf{Prediction gain in bits.} The left columns pool channels. The right columns show per-channel gains for bits 1--3.}
\label{tab:prior}
\tabsetup
\starttab{lrrrrrr}
Layer & Bits 1--3 & Bits 4--8 & Share $R_3$ & Bottom quartile & Top quartile & Gap\\
\midrule
1&.6417&.1014&86.4\%&.4104&.9714&.5610\\
6&.3068&.0284&91.5\%&.2064&.5213&.3150\\
15&.1632&.0126&92.8\%&.1045&.3262&.2217\\
30&.2082&.0185&91.8\%&.1412&.3587&.2175\\
Pooled&.3300&.0403&\textbf{89.1\%}&.2156&.5444&\textbf{.3288}\\
 
\stoptab
\end{table}

\subsection{Channel heterogeneity and estimator sensitivity}
We use these predictors only to measure dependence. RTPC derives its tables from the prior and selects depths from the current block. On the analysis folds, we rank channels by $\sum_{j=1}^3 I(B_j;Q'_j\mid Q_{j-1})$ and select the top and bottom 384 per layer. The held-out gap is .3288 bits (95\% interval $[.2754,.3770]$, \tbl{prior}). Independent shuffles with fixed groups reduce it to .00138 bits.

With per-channel predictors, the preceding frame reduces held-out log loss by .3449 bits for bits 1--3 and increases it by .0456 bits for bits 4--8. Adding 32 pseudo-observations centered on single-frame probabilities gives gains of .3449 and .0321 bits. A four-group jackknife correction to empirical conditional mutual information gives bits 1--3 an 86.2\% share of the gain. Under the Gaussian prior, this share is 94.97\%, 94.14\%, and 92.44\% at $\rho=.30,.60,.80$, respectively.

\clearpage
\section{Generation and Evaluation Protocol}\label{app:protocol}
\subsection{Models and paired inputs}
Self Forcing uses four denoising steps. Its three latent frames per block decode to nine video frames for the first block and twelve for each subsequent block. Wan WorldPlay (Wan, based on Wan2.2) and HY-WorldPlay (HY) use four latent frames per block, yielding thirteen video frames initially and sixteen per block thereafter (\tbl{protocol}).

\begin{table}[H]
\caption{\textbf{Full-history evaluation.} Resolution is width by height. $F$ counts latent frames per block and $J$ counts blocks available at the final read. $N$ is the number of paired inputs. Frame numbers are one-based and intervals include both endpoints.}
\label{tab:protocol}
\tabsetup
\starttab{llrrrrr}
Backbone and length & Resolution & $F$ & $J$ & $N$ & Main interval & Last 30 frames\\
\midrule
Self Forcing, 117 & $832\times480$ &3&9&128&10--117&88--117\\
Self Forcing, 717 & $832\times480$ &3&59&32&10--717&688--717\\
Wan WorldPlay, 173 & $1280\times704$ &4&10&128&14--173&144--173\\
Wan WorldPlay, 509 & $1280\times704$ &4&31&32&14--509&480--509\\
HY-WorldPlay, 285 & $832\times480$ &4&17&32&14--285&256--285\\
\stoptab
\end{table}

In \tbl{main}, we use 128 inputs each for Self Forcing and Wan and the first 32 camera inputs for HY. The 117-frame comparisons in \fig{early} and \tbl{abl} use the last 32 Self Forcing prompts, which are disjoint from those used for bitwise analysis. For long videos, we use the first 32 inputs of each backbone. Wan retains all 44 latent frames at 173 video frames and all 128 at 509 video frames. We use the same scalar quantizer, prior, and candidate depths across backbones.

For each input, we match initial and stepwise noise, sampler, positional coordinates, and decoding settings across methods. Each method reads its own history. For equivalence checks, we compare all latents and RGB frames. The WorldPlay models draw initial images from the same source. We fix the text, camera intrinsics and extrinsics, and actions for each comparison. HY refreshes the context block by block with two-way spatial sequence parallelism across two GPUs. Of the 32 HY trajectories, 16 advance 71 steps and 16 advance 36 steps and retrace 35.

\subsection{Reference fidelity}
The main interval $\mathcal W$ begins with the first block that reads history and ends at the last frame. It includes any initial period of full-precision reads. \tbl{common} restricts the interval to frames for which all methods in that table read compressed history. For input $i$, let $Y_{if}$ and $Y^{(a)}_{if}$ be the RGB frames from BF16 and method $a$, respectively, with $M$ color components in $[0,1]$ per frame. We compute
\begin{equation}
 e_i^{(a)}(\mathcal W)=\frac{\sum_{f\in\mathcal W}\|Y^{(a)}_{if}-Y_{if}\|_2^2}{M|\mathcal W|},
 \qquad
 \operatorname{PSNR}^{(a)}(\mathcal W)=
 \frac{1}{N}\sum_{i=1}^N10\log_{10}\frac{1}{e_i^{(a)}(\mathcal W)} .
 \label{eq:psnr}
\end{equation}
We pool squared errors separately for each interval. Identical frames contribute zero error. For frames logged at the 100~dB limit, using a mean squared error of $10^{-10}$ instead of zero leaves PSNR unchanged to two decimal places. The qualitative figures report scores for individual frames.

We average SSIM over color channels and compute LPIPS with AlexNet features after mapping RGB values to $[-1,1]$. For both metrics, we average over the selected frames and then over videos, weighting each video equally. For each paired interval, we resample inputs with replacement 10,000 times and take the 2.5th and 97.5th percentiles of the mean differences. We compute relative changes from ratios of unrounded means.

\clearpage
\subsection{Perceptual quality and block boundaries}
VBench \citep{vbench} subject and background consistency use the entire video. Other dimensions start with the first history-conditioned block. For temporal warping error (TWE), we resize the flow inputs to $640\times352$ and align adjacent frames using bidirectional RAFT-small \citep{raft}. Let $\Omega_t$ denote pixels passing the forward--backward consistency test, $L_t$ luminance, and $v$ optical flow. For a boundary between frames $t$ and $t+1$ we compute
\begin{equation}
 e_t=\frac{1}{|\Omega_t|}\sum_{p\in\Omega_t}|L_t(p)-L_{t+1}(p+v_{t\to t+1}(p))|.
\end{equation}
For TWE in \tbl{quality}, we evaluate only pairs that cross block boundaries. These account for eight of the 107 adjacent frame pairs in the main interval for 117-frame Self Forcing videos.

\begin{table}[H]
\caption{\textbf{Perceptual quality and block boundaries.} Six VBench dimensions on a 0--100 scale and temporal warping error (TWE) across adjacent blocks. Each backbone uses 128 inputs.}
\label{tab:quality}
\tabsetup
\starttab{lrrrrrrrr}
Method&GiB\dn&Subject\up&Background\up&Imaging\up&Aesthetic\up&Smoothness\up&Anti-flicker\up&TWE\dn\\
\midrule
\bandhead{9}{Self Forcing\quad 117 frames}
BF16 KV&7.230&94.10&96.15&69.59&64.41&98.45&96.95&.01534\\
\ours\tier{C}&0.960&94.10&96.13&69.63&64.39&98.44&96.93&.01538\\
\ours\tier{D}&0.508&93.82&95.94&69.52&64.21&98.43&96.97&.01614\\
\bandhead{9}{Wan WorldPlay\quad 173 frames}
BF16 KV&12.085&87.56&91.55&69.79&58.16&98.50&96.63&.01035\\
\ours\tier{C}&1.605&87.55&91.58&69.69&58.19&98.51&96.66&.01032\\
\ours\tier{D}&0.850&87.50&91.56&69.46&58.23&98.53&96.72&.01047\\
 
\stoptab

\end{table}

On Self Forcing and Wan, cross-block TWE differs from BF16 by at most .00004 for tier C. For tier D, it increases by .00080 and .00012, respectively. Both tiers stay within 0.4 points of BF16 on all six VBench dimensions. VBench measures properties of the generated video itself, whereas \tbl{main} measures fidelity to a paired reference.

\subsection{Pairing and statistical unit}
All methods share a BF16 reference and the same initial and stepwise noise for each input, but each evolves from its own history. For camera-conditioned videos, we also match the source image, poses, and actions. We report results separately for HY and Wan because they share some camera inputs.

\tbl{abl}a covers frames 10--117 for the last 32 Self Forcing inputs in \tbl{main}, including the delayed schedule's initial BF16 phase. For the same inputs, \app{time} starts scoring when read precision matches across schedules, at frame 34 for four bits and frame 22 for two bits. \tbl{abl}b uses the main intervals in \tbl{protocol}.

We compute one mean difference per video before resampling. Each bootstrap draw keeps all frames and methods for a given input together. Each confidence interval refers to a single comparison. In the qualitative figures, single-frame PSNR uses only the pixels of the displayed frame.

\subsection{Hardware}
All results in \tbl{main} use NVIDIA A100 GPUs, one for Self Forcing and Wan and two for HY. For the 509-frame Wan results in \tbl{horizon}, each VAR-Q configuration uses A800 GPUs for 24 inputs and an A100 for eight. We verify the input, noise, and BF16 reference for every pair. All measurements in \tbl{efficiency} use the same RTX~4090.

\section{Baselines and Budget Matching}\label{app:baselines}
\subsection{Projected keys and values}
\key{Full precision and KIVI}
At 117 frames, Self Forcing stores 7,763,558,880 bytes of BF16 keys and values or 3,881,779,680 bytes of BF16 shared activations. With shared activations, the model recomputes both projections on each read. KIVI-2 quantizes keys per channel and values per token. We count two-bit payloads, padding, and dequantization parameters.

\key{QVG and QVG-Pro}
On Self Forcing and Wan, we retain the cache updates, clustering, quantization, and reads of \href{https://github.com/svg-project/Quant-VideoGen/tree/0601468f2dbba6a17ac7086faec6d41527cad188}{Quant-VideoGen revision \texttt{0601468}}. Keys and values each use 256 centroids per stage and two-bit residuals (\tbl{qvg}). On A100 we store residual scales in E4M3FN and cast them to BF16 for accumulation during decoding. RTX~4090 tests use the native kernels.

\begin{table}[H]
\caption{\textbf{QVG schedules and quantization.} Group size counts scalars. Periods count generated blocks. The same schedule is used for both lengths of a backbone.}
\label{tab:qvg}
\tabsetup
\starttab{lrrrr}
Method & Clustering stages & Group size & Self Forcing period & Wan period\\
\midrule
QVG&1&64&8&2\\
QVG-Pro&4&16&8&2\\
\stoptab
\end{table}

For both Self Forcing lengths, QVG and QVG-Pro compress the first eight blocks before generating the ninth. The first read of compressed history occurs at frame 94, while the main interval begins at frame 10. HY refreshes the context across two GPUs. We pass complete pairs of refreshed blocks to the same QVG codec in chronological order and keep any unpaired block in BF16. \fig{storage} shows how the schedule affects peak cache memory on Self Forcing.

\key{VAR-Q}
We use the four- and six-bit quantizers and packing and unpacking kernels from \href{https://github.com/lujiaji/VAR-Q/tree/94d8959162d3033080d4dd6576367b38b748bf57}{VAR-Q revision \texttt{94d8959}}. Groups contain 1,560 tokens for Self Forcing, 880 for Wan, and 1,560 for HY, with a scale per channel. Resident bytes include padding, scales, and indices. A 128-dimensional head occupies 16 packed 32-bit words at four bits and 26 at six bits. Each backbone's attention implementation reads the unpacked history and keeps current tokens in BF16. We evaluate this configuration for fidelity and memory only, without timing the official fused kernel.

\subsection{Per-channel activation quantization}
At each write, XQuant-4 and XQuant-2 group visual tokens within each channel following \citet{xquant}. Within each channel, groups of up to 128 tokens share a BF16 offset $l$ and scale $s$. We fix the bit width $b$ from the first write. For a nonconstant group with minimum $l$ and maximum $u$, we compute
\begin{equation}
 s=\frac{u-l}{2^b-1},\quad
 q=\operatorname{clip}\!\left(\operatorname{round}((x-l)/s),0,2^b-1\right),\quad
 \widehat x=l+sq .
\end{equation}
Constant groups decode to their mean. A full group requires 0.25 extra bits per scalar. Each block contains 4,680 tokens for Self Forcing, 3,520 for Wan, and 6,240 for HY. The last groups contain 72, 64, and 96 tokens, respectively. Each stores only its actual payload and one pair of statistics.

\subsection{PaceKV operating points}
Let $P$ denote peak BF16 cache memory for a given backbone and target length. For tiers A, B, and E, we set $B$ to $\lfloor P/3\rfloor$, $\lfloor P/5\rfloor$, and $\lfloor P/24\rfloor$, respectively. Tiers C and D budget 4.25 and 2.25 bits per scalar of $X$, respectively, plus an allowance for indexing on Self Forcing and Wan or for positional and camera data on HY (\app{system}). The target length determines $B$ for evaluation. Once $B$ is set, Eqs.~\eqref{eq:budget} and~\eqref{eq:planes} use only the current block count and fixed model and codec parameters. All encoded blocks receive the same plane count after each write.

\begin{table}[H]
\caption{\textbf{Self Forcing at 117 frames.} The final plane count is per layer per block. The shortest prefix counts bits across three latent frames for a single channel and position at the last read.}
\label{tab:grades}
\tabsetup
\starttab{lrrrr}
Tier&Cap (bytes)&Initial BF16 blocks&Final planes&Shortest prefix (bits)\\
\midrule
\tier{A}&2,587,852,960&5&36,864&24\\
\tier{B}&1,552,711,776&3&29,396&18\\
\tier{C}&1,031,098,080&2&19,489&12\\
\tier{D}&545,875,680&1&10,273&6\\
\tier{E}&323,481,620&0&6,049&3\\
\stoptab
\end{table}

Tier A retains all eight bits of every symbol after its BF16 phase (\tbl{grades}). Its measured peak of 2,156,552,320 bytes falls below the cap. At tiers D and E, some prefixes end within the joint path. Panels (a) and (b) of \fig{front} plot video-level PSNR against measured peak cache memory.

\clearpage
\section{Timing of the First Lossy Write}\label{app:time}
The two schedules in \fig{early} use the same byte budget, quantizer, and generation conditions. Both quantize the shared activations in groups of up to 128 tokens per channel. The delayed schedule keeps the first $m$ blocks in BF16. After write $m+1$, both histories have the same format. Self Forcing generates $12j-3$ frames through block $j$, so frame $12m+10$ starts the first block for which both schedules read history at the same precision.

\begin{table}[H]
\caption{\textbf{Later reads at matched precision.} We use the same 32 inputs as in \tbl{abl}a. Immediate and delayed report mean LPIPS over the aligned interval. Tail $\Delta$ is the difference in LPIPS (delayed minus immediate) over the last 30 frames.}
\label{tab:align}
\tabsetup
\starttab{crcrrrrr}
Bits & Peak MiB & $m$ & Aligned frames & Immediate & Delayed & Reduction & Tail $\Delta$\\
\midrule
2&521.28&1&22--117&.19705&.16505&\textbf{16.2\%}&$-0.02117$\\
4&984.02&2&34--117&.11614&.06532&\textbf{43.8\%}&$-0.03868$\\
 
\stoptab
\end{table}

At four bits, the mean paired difference in LPIPS over the 84 aligned frames is $-.05081$ (95\% interval $[-.07129,-.03293]$). At two bits, keeping only the first block in BF16 yields a difference of $-.03200$ over 96 aligned frames (95\% interval $[-.04451,-.02060]$).

\tbl{align} isolates the timing of the first lossy write. At both bit widths, each run continues from its own history, and the delayed schedule yields lower mean LPIPS even after read precision matches.

\section{Prefix Allocation and Channel-Wise Depth}\label{app:order}
\subsection{Quantization timing and subsequent allocation}
\tbl{progressive} covers frames 10--117, the same interval as \tbl{abl}a. Within each tier, delayed XQuant, both framewise schedules, and PaceKV first read compressed history in the same block. XQuant uses each group's extrema to quantize its values. Both framewise schedules and PaceKV use the eight-bit symbols in Eq.~\eqref{eq:scalar}. The framewise schedules differ only in the prefix length allowed after each write.

\begin{table}[H]
\caption{\textbf{Fidelity under different precision schedules.} Self Forcing, 117 frames, 32 paired inputs. PSNR is in dB. XQuant uses four bits at C and two at D.}
\label{tab:progressive}
\tabsetup
\starttab{lrrrrrr}
&\multicolumn{3}{c}{Tier C budget}&\multicolumn{3}{c}{Tier D budget}\\
\cmidrule(lr){2-4}\cmidrule(lr){5-7}
Schedule&PSNR\up&SSIM\up&LPIPS\dn&PSNR\up&SSIM\up&LPIPS\dn\\
\midrule
XQuant, immediate&23.51&.8483&.09341&18.47&.6990&.18029\\
XQuant, delayed&28.02&.9169&.05081&19.53&.7545&.14671\\
Framewise, fixed length&24.42&.8867&.06310&17.01&.6558&.24119\\
Framewise, progressive&29.03&.9320&.04010&23.05&.8640&.09087\\
\ours\textbf{PaceKV}&29.03&.9320&.04010&23.23&.8665&.08816\\
 
\stoptab
\end{table}

At the same first encoding time and final rate, progressive framewise coding improves PSNR, SSIM, and LPIPS over fixed-length prefixes at both budgets. This comparison isolates the effect of adjusting prefix lengths as the cache grows. The pixelwise agreement between tier C and progressive framewise coding in Section~\ref{sec:abl} holds for all 128 Self Forcing inputs, including the 32 in \tbl{progressive}.

Over the main interval, the mean paired LPIPS difference between PaceKV and delayed XQuant is $-.01071$ at tier C and $-.05855$ at tier D. The corresponding 95\% confidence intervals are $[-.01776,-.00437]$ and $[-.07489,-.04355]$.

\clearpage
\subsection{Plane counts at each write}
For Self Forcing, $F=3$, $S=1{,}560$, $d=1{,}536$, and $L=30$. Each plane occupies 195 bytes. The means and scales cost 18,432 bytes per layer per block. Layer indices, the scalar table, and the joint tables occupy 480, 2,080, and 5,760 bytes, respectively. After converting to prefixes, $t$ historical blocks occupy
\begin{equation}
 P(t)=8{,}320+30t(18{,}432+195n_t)\ \text{bytes}.
\end{equation}
\begin{table}[H]
\caption{\textbf{Planes per layer and block.} BF denotes BF16. Bold marks the first partial nine-bit path. One round uses 4,608 planes.}
\label{tab:planes}
\tabsetup
\starttab{lrrrrrrrrr}
Tier & Write 1 & 2&3&4&5&6&7&8&9\\
\midrule
C&BF&BF&36,864&36,864&35,156&29,281&25,084&21,937&19,489\\
D&BF&36,864&31,009&23,233&18,567&15,457&\textbf{13,235}&11,569&10,273\\
E&36,864&27,552&18,337&\textbf{13,729}&10,964&9,121&7,804&6,817&6,049\\
\stoptab
\end{table}

Complete depth-three paths require $9d=13{,}824$ planes (\tbl{planes}). Tier D first falls below this threshold at the seventh write, affecting reads from frame 82 onward. Tier E crosses it at the fourth write, affecting reads from frame 46 onward. Tier C stays above it throughout. Omitting the joint tables leaves the plane counts unchanged at tiers C and D and frees space for one additional plane at the second write at tier E. In \tbl{abl}b, we match plane counts at every write and vary only the bit order and decoding.

\subsection{Joint depth and channel selection}
\begin{table}[H]
\caption{\textbf{LPIPS by joint depth.} Self Forcing, 117 frames, 32 inputs. Bold marks column minima.}
\label{tab:modes}
\tabsetup
\starttab{lrrrr}
&\multicolumn{2}{c}{Tier D}&\multicolumn{2}{c}{Tier E}\\
\cmidrule(lr){2-3}\cmidrule(lr){4-5}
Joint depth&Main\dn&Tail\dn&Main\dn&Tail\dn\\
\midrule
Framewise $k=0$&.09087&.22515&.18184&.42787\\
Fixed $k=2$&.09087&.22515&.17352&.39937\\
Fixed $k=3$&.08913&.21887&.16620&.37266\\
\ours\textbf{Per-channel}&\textbf{.08816}&\textbf{.21544}&\textbf{.16331}&\textbf{.36901}\\
\stoptab
\end{table}

For three frames, a complete joint path for the leading $k$ bits requires $3k$ bits. At tier D, the shortest prefix contains six bits per position and channel, so fixed $k=2$ and framewise coding give identical results. At tier E, some prefixes contain only three bits. Joint estimation therefore applies even at $k=2$ (\tbl{modes}).

Across channel quartiles ordered by increasing temporal dependence (\fig{signal}d), prediction gains for the leading bits are .2156, .2782, .3412, and .5444 bits. The encoder selects $k=3$ in 37.9\%, 47.8\%, 56.4\%, and 74.5\% of cases, respectively. The local reconstruction criterion thus selects deeper paths more often for channels with stronger temporal dependence.

\clearpage
\section{Long-Horizon Fidelity}\label{app:long}
\begin{figure}[H]
\centering
\picturefile[.87]{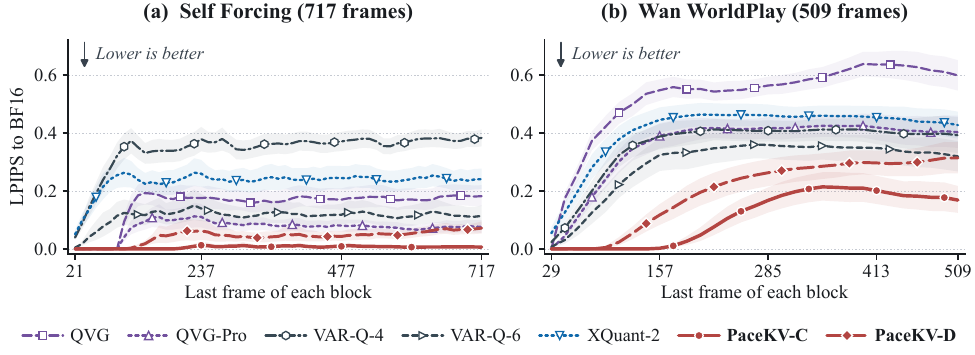}
\caption{\textbf{Blockwise LPIPS during full-history generation.} Each point averages LPIPS within a block and then across 32 matched videos. The x-axis marks each block's last frame. The points at 717 and 509 show averages over frames 706--717 and 494--509, respectively. Shading shows pointwise 95\% bootstrap intervals over inputs. Lower values indicate greater fidelity to the BF16 trajectory.}
\label{fig:curve}
\end{figure}

With the budget fixed for each video, tier D initially holds eight blocks in BF16 on Self Forcing and four on Wan. The first reads of compressed history occur at frames 106 and 78, respectively. The earliest frames at which a prefix can fall short of a full joint path are 526 and 366, respectively. \fig{curve} shows the blockwise scores underlying \tbl{horizon}.

\subsection{Late intervals and final blocks}
\tbl{longtail} reports fidelity over two nested intervals for each backbone. The longer interval covers the last 20 blocks for Self Forcing and the last 10 for Wan. The shorter interval covers only the final block. We pool squared errors separately for each interval in Eq.~\eqref{eq:psnr}.

\begin{table}[H]
\caption{\textbf{Late and final-block fidelity.} Self Forcing uses frames 478--717 and 706--717. Wan uses frames 350--509 and 494--509. PSNR is in dB. Bold marks the best value per backbone and column.}
\label{tab:longtail}
\tabsetup\footnotesize
\starttab{lrrrrrr}
&\multicolumn{3}{c}{Late interval}&\multicolumn{3}{c}{Final block}\\
\cmidrule(lr){2-4}\cmidrule(lr){5-7}
Method&PSNR\up&SSIM\up&LPIPS\dn&PSNR\up&SSIM\up&LPIPS\dn\\
\midrule
\bandhead{7}{Self Forcing, 717 frames}
QVG&21.02&.7693&.17652&20.58&.7635&.18199\\
QVG-Pro&26.30&.8785&.07487&26.25&.8764&.07633\\
VAR-Q-4&16.89&.6244&.37414&16.49&.6201&.38301\\
VAR-Q-6&23.42&.8202&.11751&23.51&.8239&.11383\\
XQuant-2&17.92&.6830&.24175&17.74&.6860&.24080\\
\ours\tier{C}&\textbf{38.98}&\textbf{.9835}&\textbf{.00764}&\textbf{38.80}&\textbf{.9852}&\textbf{.00645}\\
\ours\tier{D}&27.60&.9005&.05784&26.53&.8827&.07181\\
\bandhead{7}{Wan WorldPlay, 509 frames}
QVG&15.65&.4461&.62201&15.46&.4045&.59837\\
QVG-Pro&17.57&.5461&.41326&17.94&.5327&.40261\\
VAR-Q-4&17.79&.5548&.40214&18.24&.5403&.39203\\
VAR-Q-6&18.87&.5993&.33889&19.69&.6072&.31932\\
XQuant-2&15.40&.4726&.44648&15.85&.4772&.42710\\
\ours\tier{C}&\textbf{23.33}&\textbf{.7525}&\textbf{.19152}&\textbf{24.71}&\textbf{.7635}&\textbf{.16849}\\
\ours\tier{D}&20.20&.6455&.30020&20.47&.6272&.31384\\
 
\stoptab
\end{table}

\subsection{Temporal coding at matched prefix lengths}\label{sec:paired-codec}
With plane counts and channel order held fixed (\tbl{abl}b), RTPC lowers tail LPIPS relative to progressive framewise coding on all 32 Self Forcing inputs, from .08284 to .06965 on average. On Wan, RTPC lowers tail LPIPS on 27 of 32 inputs, with the mean over all 32 falling from .33512 to .31380.

\clearpage
\section{Cache Accounting and Single-GPU Deployment}\label{app:system}
\subsection{Peak resident history}
Let $P_a(t)$ count resident bytes at event $t$ for method $a$, including payloads, quantization parameters, tables, positional data, and indices. We count each allocation once and sum across GPUs at each event. Tables~\ref{tab:main} and~\ref{tab:horizon} report
\begin{equation}
 P_a^{\max}=\max_t P_a(t),\qquad
 R_a^{\mathrm{peak}}=P_{\mathrm{BF16\,KV}}^{\max}/P_a^{\max}.
 \label{eq:resident}
\end{equation}
The cache includes blocks awaiting encoding. The last block reads history without writing back. Peak GPU memory also includes weights, temporary projections, workspaces, and video decoding.

\key{HY accounting} Across two GPUs, BF16 history occupies $68\times1{,}560\times2{,}048\times54\times2\times2\times2$ bytes (87.407~GiB) for 68 latent frames, 1,560 positions, width 2,048, 54 layers, two branches, keys and values, and two bytes per scalar. XQuant and PaceKV share $X$ across branches. HY includes positional and camera data in each BF16 block and reserves the same space before allocating planes (Eq.~\eqref{eq:budget}, Algorithm~\ref{alg:cache}).

\begin{figure}[H]
\centering
\picturefile[.96]{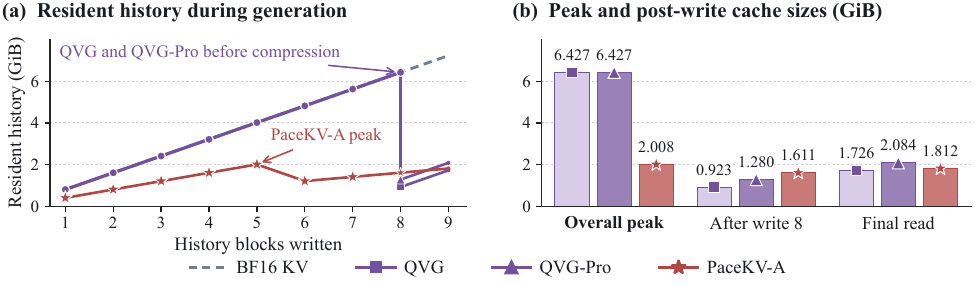}
\caption{\textbf{Self Forcing, 117 frames.} (a) QVG and QVG-Pro match BF16 until compression at write eight. PaceKV-A peaks after write five. (b) Peak cache size and sizes after writes eight and nine (final read). All 128 inputs follow the same schedule.}
\label{fig:storage}
\end{figure}

\subsection{Post-compression size, final read, and peak}
QVG and QVG-Pro compress 37,440 tokens at write eight, then add 0.803~GiB of BF16 history (\fig{storage}). Tiers B--E shorten prefixes to fit block nine, so the three sizes per tier differ by less than 17~KiB and round to the same value (\tbl{accounting}).

\begin{table}[H]
\caption{\textbf{Self Forcing, 117 frames.} Ratios use unrounded BF16 and method sizes at each event or their respective peaks (Eq.~\eqref{eq:resident}).}
\label{tab:accounting}
\tabsetup
\starttab{lrrrrrr}
&\multicolumn{2}{c}{After write eight}&\multicolumn{2}{c}{Final read, nine blocks}&\multicolumn{2}{c}{Peak over generation}\\
\cmidrule(lr){2-3}\cmidrule(lr){4-5}\cmidrule(lr){6-7}
Method&GiB&Ratio&GiB&Ratio&GiB&Ratio\\
\midrule
BF16 KV&6.427&1.00\(\times\)&7.230&1.00\(\times\)&7.230&1.00\(\times\)\\
KIVI-2&1.208&5.32\(\times\)&1.359&5.32\(\times\)&1.359&5.32\(\times\)\\
QVG&0.923&6.97\(\times\)&1.726&4.19\(\times\)&6.427&1.12\(\times\)\\
QVG-Pro&1.280&5.02\(\times\)&2.084&3.47\(\times\)&6.427&1.12\(\times\)\\
VAR-Q-4&1.611&3.99\(\times\)&1.812&3.99\(\times\)&1.812&3.99\(\times\)\\
VAR-Q-6&2.615&2.46\(\times\)&2.942&2.46\(\times\)&2.942&2.46\(\times\)\\
XQuant-4&0.854&7.52\(\times\)&0.961&7.52\(\times\)&0.961&7.52\(\times\)\\
XQuant-2&0.452&14.20\(\times\)&0.509&14.20\(\times\)&0.509&14.20\(\times\)\\
\ours\tier{A}&1.611&3.99\(\times\)&1.812&3.99\(\times\)&2.008&3.60\(\times\)\\
\ours\tier{B}&1.446&4.44\(\times\)&1.446&5.00\(\times\)&1.446&5.00\(\times\)\\
\ours\tier{C}&0.960&6.69\(\times\)&0.960&7.53\(\times\)&0.960&7.53\(\times\)\\
\ours\tier{D}&0.508&12.64\(\times\)&0.508&14.22\(\times\)&0.508&14.22\(\times\)\\
\ours\tier{E}&0.301&21.33\(\times\)&0.301&24.00\(\times\)&0.301&24.00\(\times\)\\
 
\stoptab
\end{table}

QVG's $6.97\times$ matches the reported $7.0\times$ after compression \citep[Appendix B.1]{qvg}. \citet[Appendix F.1]{coral} use a similar convention for HY. QVG-Pro is smaller after write eight, but PaceKV-A uses 13.0\% less at the final read and 68.7\% less at peak.

\clearpage
\subsection{Generation-stage memory and latency}\label{sec:syscost}
For \tbl{efficiency}, we use the same 16 inputs and RTX~4090 for two groups of measurements. The first group comprises BF16 KV, QVG, QVG-Pro, and XQuant-2, and the second comprises PaceKV-C and PaceKV-D. We warm up each method separately and rotate the order within each group. XQuant-2 computes rotary position coefficients for each block. PaceKV reuses the coefficients for repeated positions \citep{rope}.

After text encoding and noise initialization, we synchronize the GPU, reset the peak memory counters, and start the timer. We synchronize again after video decoding. We take the median latency of three runs per input, then average across inputs. For peak GPU memory, we report the maximum total size of active allocations across runs.

\subsection{Full-pipeline memory at different video lengths}
For the capacity measurements, we start a fresh process per configuration and compute rotary coefficients block by block. At each length, we fix one prompt and seed and match initial and stepwise noise across methods. The full history stays on the GPU. Measurements include noise initialization, text encoding, generation, and video decoding. We release the text encoder after use.

\begin{table}[H]
\caption{\textbf{Full-pipeline peak GPU memory (GiB) on one RTX~4090.} Self Forcing, $832\times480$, one input per length. BF16 ran out of memory at 249 frames, so we did not test it at 477 frames.}
\label{tab:fullpeak}
\tabsetup
\starttab{lrrr}
Method&117 frames\dn&237 frames\dn&477 frames\dn\\
\midrule
BF16 KV&13.71&22.14&\NA\\
QVG&13.71&13.72&19.19\\
QVG-Pro&13.71&13.72&20.62\\
XQuant-2&13.71&13.72&13.73\\
\ours\tier{C}&13.71&13.72&13.73\\
\ours\tier{D}&13.71&13.72&13.73\\
 
\stoptab
\end{table}

At 117 frames, memory use peaks during text encoding for all six methods. At 237 frames, all compressed configurations peak at 13.72~GiB, 38.0\% below BF16 (\tbl{fullpeak}). At 477 frames, the final read accesses 39 blocks of history. BF16 keys and values alone would occupy 31.33~GiB. The measured full-pipeline peak is 13.73~GiB for each of PaceKV-C, PaceKV-D, and XQuant-2.

\subsection{Time by stage}
\begin{table}[H]
\caption{\textbf{Time per stage in seconds.} We profile one shared input per length in a separate run, computing rotary coefficients block by block. We sum CUDA event times for each stage. Writes include copying, encoding, and truncation.}
\label{tab:phases}
\tabsetup
\starttab{lrrrrr}
Representation & Write & Prefix decode & Reproject & Rotate and assemble & Attention\\
\midrule
\bandhead{6}{Self Forcing\quad 117 frames}
BF16 activations&0.006&\NA&2.677&4.025&7.764\\
Framewise $k=0$&0.171&1.184&2.623&4.011&7.761\\
Fixed $k=3$&0.242&1.193&2.632&4.025&7.768\\
\ours\tier{D}&0.842&2.587&2.605&4.052&7.757\\
\bandhead{6}{Self Forcing\quad 477 frames}
BF16 activations&0.024&\NA&47.016&60.695&115.482\\
Framewise $k=0$&0.940&21.014&45.887&61.049&115.453\\
Fixed $k=3$&1.231&20.893&45.901&60.795&115.490\\
\ours\tier{D}&3.863&20.907&45.767&61.153&115.507\\
 
\stoptab
\end{table}

At 477 frames, selecting the depth per channel adds 2.63~s to the total write time relative to fixed $k=3$. Prefix decoding takes about 20.9~s in both cases (\tbl{phases}). These measurements include first-call overhead. In a separate run with rotary coefficient reuse, we time four prompts with three repeats each. Generation takes 267.18~s for tier C and 272.52~s for tier D, with peak GPU memory of 8.65 and 7.96~GiB, respectively. Both tiers retain the same positions and therefore reconstruct the same number of keys and values.

\clearpage
\section{Local Detail, Camera Revisits, and Long Videos}\label{app:examples}
\begin{figure}[H]
\centering
\picturefile[.731]{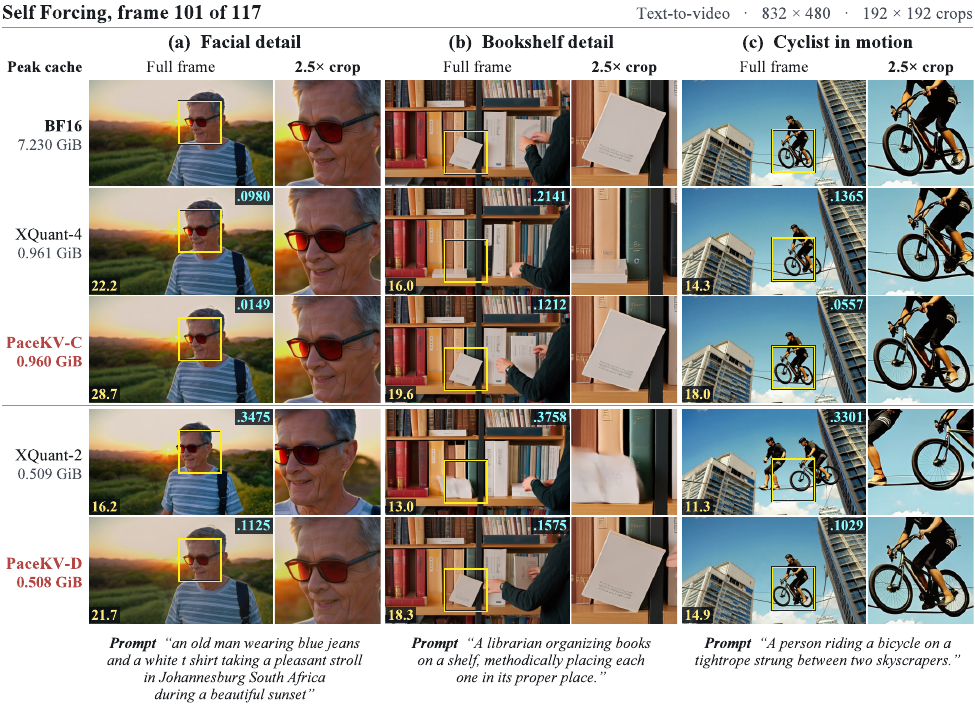}
\caption{\textbf{Local detail at matched peak cache sizes.} Self Forcing, frame 101. We pair tiers C and D with XQuant-4 and XQuant-2. Boxes mark corresponding $192\times192$ crops. Here and in \fig{camera}, labels give full-frame PSNR (dB, bottom left) and LPIPS (top right).}
\label{fig:local}
\end{figure}
\begin{figure}[H]
\centering
\picturefile[.775]{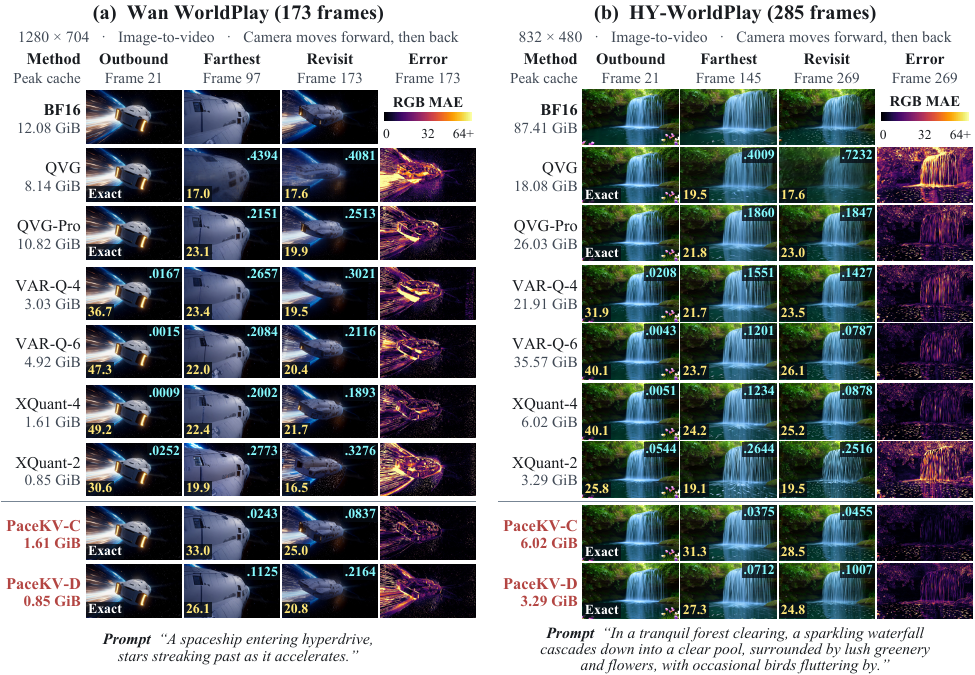}
\caption{\textbf{Camera revisits.} Columns one and three share a camera pose, though objects may move. Exact marks a pixel-for-pixel match to BF16. The last column shows mean absolute RGB error per pixel at the revisit, clipped at 64.}
\label{fig:camera}
\end{figure}

\clearpage
\begin{figure}[H]
\centering
\picturefile[.872]{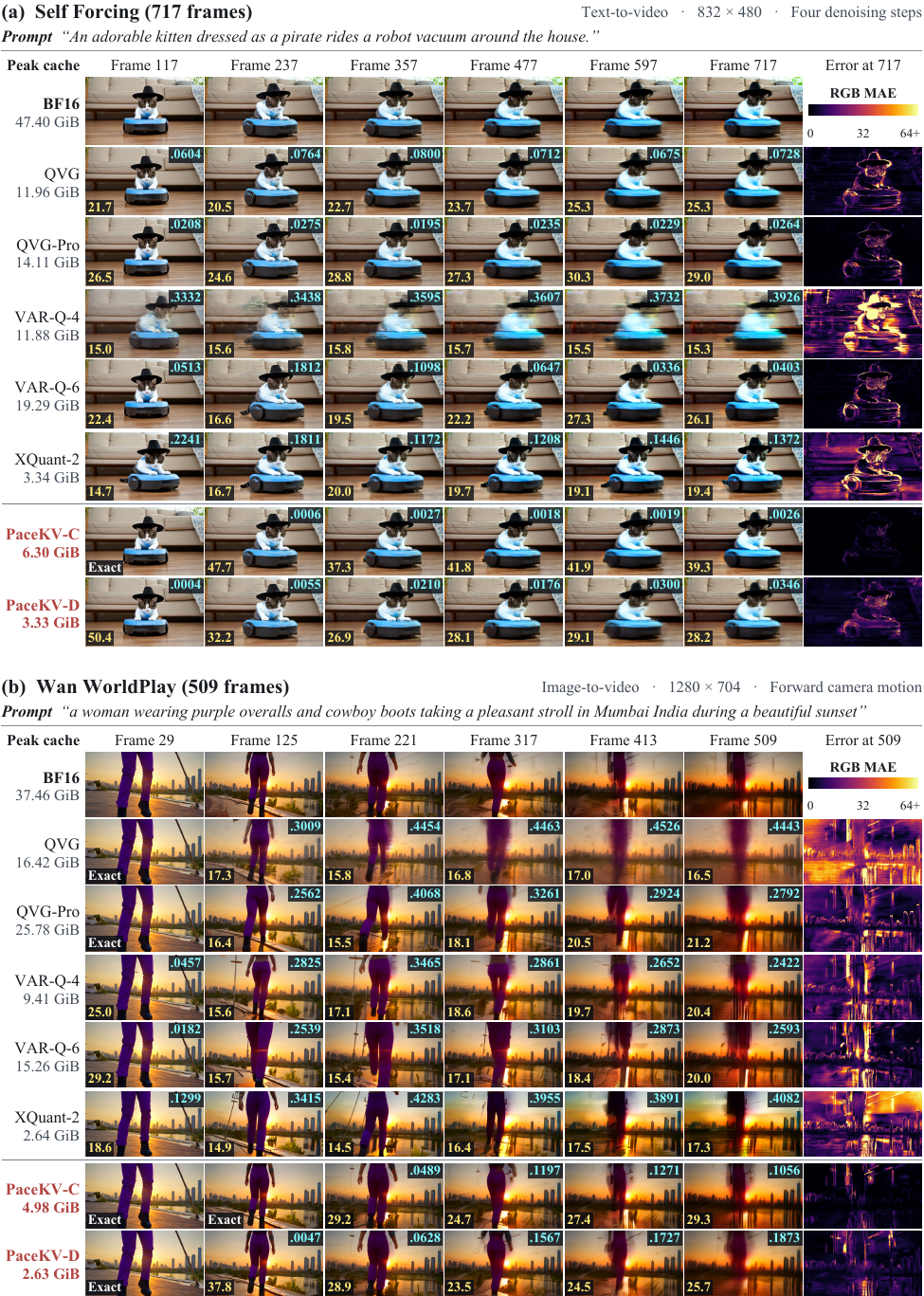}
\caption{\textbf{Additional long videos.} A kitten on a robot vacuum and a sunset walk in Mumbai illustrate every configuration in \tbl{horizon}. Yellow and cyan labels show full-frame PSNR (dB) and LPIPS, respectively. Exact marks a pixel-for-pixel match to BF16. The last column shows the mean absolute RGB error per pixel in the final frame, clipped at 64.}
\label{fig:varqual}
\end{figure}

\clearpage
\section{Common Lossy Interval and Paired Comparisons}\label{app:pairs}
\subsection{Scoring only frames generated with compressed history}
On Self Forcing, QVG and QVG-Pro first read compressed history at frame 94. All methods in \tbl{common} therefore read compressed history throughout frames 94--117.

\begin{table}[H]
\caption{\textbf{Common lossy interval on Self Forcing.} Frames 94--117, 128 paired inputs. Video PSNR pools squared errors over these 24 frames. Bold marks the best value in each column.}
\label{tab:common}
\tabsetup
\starttab{lrrr}
Method&PSNR (dB)\up&SSIM\up&LPIPS\dn\\
\midrule
KIVI-2&17.15&.6084&.28300\\
QVG&22.15&.7653&.11766\\
QVG-Pro&27.28&.8867&.04875\\
VAR-Q-4&17.20&.5804&.35111\\
VAR-Q-6&22.07&.7632&.15104\\
XQuant-4&21.88&.7590&.15913\\
XQuant-2&17.02&.6071&.26991\\
\ours\tier{A}&\textbf{32.93}&\textbf{.9394}&\textbf{.03259}\\
\ours\tier{B}&29.01&.8864&.07042\\
\ours\tier{C}&24.89&.8408&.09480\\
\ours\tier{D}&18.55&.6606&.23150\\
\ours\tier{E}&16.00&.5491&.40839\\
 
\stoptab
\end{table}

Over this interval, PaceKV-A improves PSNR by 5.65~dB and reduces LPIPS by 33.2\% relative to QVG-Pro.

\subsection{Paired comparisons across three backbones}\label{sec:pairs-short}
Tables~\ref{tab:shortpairs} and~\ref{tab:longpairs} use the same main intervals as Tables~\ref{tab:main} and~\ref{tab:horizon} (\tbl{protocol}). For each video, we average LPIPS over frames and subtract the baseline score from the PaceKV score. Negative differences indicate higher fidelity to BF16. The second column counts inputs with negative differences. Each video has equal weight in the mean difference. We compute confidence intervals from 10,000 paired bootstrap samples.

\begin{table}[H]
\caption{\textbf{Paired differences in mean LPIPS.} We score frames 10--117 on Self Forcing, 14--173 on Wan, and 14--285 on HY. Peak resident storage appears in \tbl{main}.}
\label{tab:shortpairs}
\pairedbody{shortpairs}
\end{table}

Compared with XQuant-4, tier C lowers LPIPS on more than 97\% of inputs for each backbone. Compared with XQuant-2, tier D lowers LPIPS on all 32 HY inputs and improves both PSNR and SSIM on 31 of them.

\clearpage
\subsection{Paired comparisons on long videos}\label{sec:pairs-long}
We use 32 inputs per backbone and score each uninterrupted video from the first block that reads history through the final frame. This covers frames 10--717 on Self Forcing and 14--509 on Wan. \tbl{longpairs} uses the same pairing procedure as \tbl{shortpairs}.

\begin{table}[H]
\caption{\textbf{Paired differences in mean LPIPS for long videos.} Each input yields one continuous rollout per method. Negative differences favor PaceKV. Peak resident storage appears in \tbl{horizon}.}
\label{tab:longpairs}
\pairedbody{paired}
\end{table}

Tier D and XQuant-2 differ in peak cache memory by less than 0.3\%. Tier D lowers mean LPIPS relative to XQuant-2 on all 32 inputs per backbone. Compared with QVG-Pro, tier C lowers mean LPIPS on all 32 inputs per backbone and tier D on 29 Self Forcing and 32 Wan inputs.

On every input of both backbones, tier C lowers mean LPIPS relative to VAR-Q-6 and tier D lowers it relative to VAR-Q-4. \fig{varqual} shows intermediate frames and final-frame errors for one example per backbone.

\end{document}